\documentclass[a4paper,11pt,twoside]{article}
\usepackage[left=2.5cm,right=2cm,top=2cm,bottom=2cm]{geometry}

\usepackage[utf8]{inputenc} 
\usepackage[T1]{fontenc}    
\usepackage{hyperref}       
\usepackage{url}            
\usepackage{booktabs}       
\usepackage{amsfonts}       
\usepackage{nicefrac}       
\usepackage{microtype}      
\usepackage{xcolor}         
\usepackage[inline]{enumitem}
\usepackage[ruled,vlined]{algorithm2e}
\usepackage{subcaption}
\usepackage{float}

\date{} 
\title{\setlength{\parindent}{0pt}
\rule{\textwidth}{1.6pt}\vspace*{-\baselineskip}\vspace{2.2pt}
\rule{\textwidth}{0.4pt}\\[\baselineskip]
{\Large\bf Surrogate Loss Gradient Descent in \\ Variational Inequalities with Linear Approximation }
\rule{\textwidth}{0.4pt}\vspace*{-\baselineskip}\vspace{3.2pt}
\rule{\textwidth}{1.6pt}\\[\baselineskip]
} 

\author{%
  \textbf{Ryan D'Orazio}\\
  Mila, DIRO\\
  Universit\'{e} de Montr\'{e}al\\
  Montr\'{e}al, Canada \\
  \texttt{ryan.dorazio@mila.quebec} \\
   \and
  \textbf{Sadhana Anand}\\
  Mila, DIRO\\
  Universit\'{e} de Montr\'{e}al\\
  Montr\'{e}al, Canada \\
  \texttt{sadhana.anand@mila.quebec}
  \and
  \textbf{Ioannis Mitliagkas} \\
  Mila, DIRO, Canada CIFAR AI Chair\\
  Universit\'{e} de Montr\'{e}al\\
  Montr\'{e}al, Canada \\
  \texttt{ioannis.mitliagkas@umontreal.ca}
  \and
  \textbf{Gauthier Gidel} \\
  Mila, DIRO, Canada CIFAR AI Chair\\
  Universit\'{e} de Montr\'{e}al\\
  Montr\'{e}al, Canada \\
  \texttt{gauthier.gidel@umontreal.ca}
}
\definecolor{mydarkblue}{rgb}{0,0.08,0.45}
\hypersetup{
    colorlinks=true,
    linkcolor=mydarkblue,
    citecolor=mydarkblue,
    urlcolor=mydarkblue
    }

\usepackage[maxbibnames=99,style=apa]{biblatex}
\usepackage[page,header]{appendix}
\usepackage{minitoc}
\usepackage{amsmath}
\usepackage{amsfonts}
\usepackage{amssymb}
\usepackage{amsthm}
\usepackage{pifont}
\usepackage{mathtools}
\usepackage{tikz}
\usepackage{pgfplots}
\pgfplotsset{compat=1.15}
\usepackage{mathrsfs}
\usepackage{graphicx}
\usetikzlibrary{arrows}

\usepackage{amsmath}
\usepackage{amsfonts}
\usepackage{amssymb}
\usepackage{amsthm}
\usepackage{pifont}
\usepackage{mathtools}

\newtheorem{theorem}{Theorem}
\newtheorem{corollary}[theorem]{Corollary}
\newtheorem{proposition}{Proposition}
\newtheorem{lemma}{Lemma}
\newtheorem{assumption}{Assumption}
\newtheorem{definition}{Definition}
\newtheorem{remark}{Remark}
\newtheorem*{assumption*}{Assumption}

\newcommand{\reals}{\mathbb{R}}

\newcommand{\vi}{\operatorname{VI}}

\newcommand{\Id}{\operatorname{Id}}
\newcommand{\diag}{\operatorname{diag}}

\newcommand{\inner}[2]{\langle #1, #2 \rangle}

\newcommand{\id}{\operatorname{Id}}

\usepackage[colorinlistoftodos,textsize=scriptsize]{todonotes}


\begin{document}
\doparttoc
\faketableofcontents

\maketitle

\begin{abstract}
Surrogate losses to approximate principled updates in prediction space have been instrumental to the success of scaling function approximation in reinforcement learning. 
These methods approximate prediction space updates with an optimization inner-loop that takes a fixed number of gradient steps on a surrogate loss. 
Despite their prevalence, existing theory and practice are disconnected with respect to the number of gradient steps. In this paper, we focus on the linear approximation case to derive sharp guarantees with a finite number of gradient steps on a surrogate loss. 
It provides a new unified approach that naturally connects the mean-path analysis of TD and LSPE, which correspond to both extremes from one step to an infinite number of inner steps, and have been previously analysed with different techniques.
Our analysis, however, gives precise insight into the compute-optimal number of gradient steps $k^\star$, which in practice is often larger than 1 but far from $k=+\infty$.
We formally show how $k^\star$ depends on problem-specific parameters such as condition numbers in prediction and feature spaces, as well as the constant cost of setting up the surrogate loss, and show that choosing such $k^\star$ improves overall complexity.
\end{abstract}

\section{Introduction}

Variational inequality problems and fixed point problems arise in many areas such as game theory, reinforcement learning, and supervised learning. 
For well-conditioned problems, e.g. strongly monotone variational inequality problems, efficient and simple algorithms exist and often resemble gradient descent~\parencite{facchinei2003finite, bauschke2017convex}.
However, in many machine learning applications it is standard to include function approximation, which no longer guarantees favourable conditioning properties with respect to model parameters.
For example, many supervised learning problems correspond to minimizing a strongly convex loss function with respect to model predictions, yet the loss with respect to model parameters will be non-convex.

Despite the lack of monotonicity properties with respect to model parameters, there has been strong empirical success in training complex models in variational inequality / fixed point problems such as: approximate dynamic programming in reinforcement learning~\parencite{bertsekas2011approximate, mnih2015human}, and policy optimization~\parencite{schulman2017proximal}.
A common recipe in these approaches is to consider the problem without function approximation and reason about principled optimization procedures in the space of model predictions $z$; such updates are typically of the form $z_{t+1} = T(z_t)$, where $T$ is a contraction.
Since $z = g(\theta)$ for model parameters $\theta$ we can pick $\theta_{t+1}$ so that $g(\theta_{t+1}) \approx T(g(\theta_t))$ where the approximation is done by optimizing a surrogate loss $\ell_t(\theta)$ often of the form of a divergence (e.g. Euclidean norm or Kullback-Leibler divergence).

In practice, $k$ steps of gradient descent are used to approximately minimize $\ell_t$ and update model parameters. 
Despite its simplicity, a small number of steps often suffices to attain strong performance in problems such as reinforcement learning.
In general, taking multiple steps with surrogate-based methods has been motivated by amortizing the cost of computing gradients with respect to model predictions~\parencite{vaswani2021general, lavington2023target}, as is the case in collecting data in reinforcement learning from an expensive simulator, and online imitation learning~\parencite{pmlr-v15-ross11a}. 
Despite its widespread use, surrogate gradient descent in variational inequalities (VIs) is not well-understood, especially with respect to the number of gradient steps. 

To better understand the behaviour of surrogate gradient descent, we consider the important fundamental case of solving VI problems with linear function approximation. 
Formally, we study the following variational inequality problem, denoted $\vi(F, \Phi)$,
\begin{equation}\label{eq:linear-vi}
   \mbox{find} \, z_\star \,\mbox{s.t.}\, \langle F(z_\star), z-z_\star\rangle \geq 0\,,  \forall z \in \{ \Phi \theta: \theta \in \reals^d\}.
\end{equation}
For problems of the form \eqref{eq:linear-vi} we will consider $k$-step surrogate gradient descent 
on the loss
\begin{equation}\label{eq:surr}
    \ell_t(\theta) = \tfrac12\|\Phi \theta - \Phi\theta_t + \eta F(z_t)\|^2,
\end{equation}
where $\eta$ is the outer-loop stepsize.
This process yields a sequence of model predictions $\{z_t = \Phi \theta_t\}_{t\geq 1}$ for which intuitively encourages $z_{t+1} \approx \Pi(z_t -\eta F(z_t))$.
The general procedure is outlined below. 
\begin{algorithm}
\caption{$k$-step surrogate gradient descent}\label{alg:surr}
 \SetAlgoLined
 \SetAlgoNoEnd
  \For{$t = 1 \leftarrow$ \KwTo $T$}{
    Compute VI operator: $F(g(\theta_t))$\\
    Set surrogate loss: $\ell_t(\theta) = \frac{1}{2}\|g(\theta) - (g(\theta_t)-\eta F(g(\theta_t))\|^2$\\
    $\tilde \theta_0 \leftarrow \theta_t$\\
    \For{$i = 0$ \KwTo $k-1$}{
    
    $\tilde \theta_{i+1} \leftarrow \tilde \theta_i - \eta_{\mathrm{in}} \nabla  \ell_t(\tilde \theta_i)$
    }
    $\theta_{t+1} \leftarrow\tilde \theta_k$
  } 
\end{algorithm}
Despite the simplicity of the linear model and the algorithm, we will show that attaining fast convergence for any $k$ while recovering existing results for $k=1$ and $k=+\infty$ all while making no linear independence assumptions on $\Phi$ is non-trivial.
With our analysis we are able to then estimate the compute-optimal number of gradient steps $k^\star$ and show how it depends on the conditioning of the operator $F$, the feature matrix $\Phi$, and the outer-loop setup cost $c$. 
Our novel analysis enables a principled explanation of why using more than one gradient step in surrogate gradient descent yields benefits in solving VIs and fixed-point problems even when $k=1$ is sufficient for convergence.

Below we summarize our contributions:
\begin{itemize}[nosep,leftmargin=10pt]
    \item A new geometric interpretation of $k$-step surrogate gradient descent as a preconditioned gradient method in prediction space.
    \item A unified analysis that applies for any $k$ unifying both extremes $k=1$ and $k=+\infty$.
    \item A formalisation of the compute-optimal number of steps $k^\star$ and closed-form estimates of its dependence on problem parameters. 
    \item A new perspective on why surrogate gradient descent provides a compute benefit in problems such as finding the TD fixed point when learning a value function in reinforcement learning.
\end{itemize}

\subsection{Related Work}
Using a surrogate loss of the form \eqref{eq:surr} was proposed by \textcite{pmlr-v119-johnson20b} and \textcite{vaswani2021general} in the context of supervised learning and policy optimization respectively.
However, they studied the case where $F = \nabla f$, i.e. the minimization problem as opposed to VI problems more generally.
In both works, monotone properties of $\nabla f$ (i.e. convexity of $f$) were not exploited; instead, results were focused on stationary point convergence.
In our case, we are required to assume $F$ to be monotone otherwise surrogate gradient descent may fail to converge for any $k$ including $k=+\infty$ unlike in the minimization case.
\textcite{lavington2023target} study surrogate methods in stochastic minimization problems with $\nabla f$ strongly monotone, where it is shown that linear convergence is attained up to a neighbourhood $\epsilon$ that upper bounds the worst-case error, for all $t$, $\ell_t(\theta_{t+1}) - \inf_\theta \ell_t(\theta)\leq \epsilon$.
In our case, we have that $\epsilon > 0$ for any $k$, but show convergence is still attainable.
\textcite{lavington2023target} also discuss the compute benefits of multiple steps under poor feature conditioning, our results can be viewed as both a refinement and generalization of such benefits to include other important factors such as loop setup cost and in a more general VI setting.

In the VI case \textcite{dorazio2025solving} study surrogate gradient descent in the general function approximation case under the $\alpha$-descent framework, the iterates $\{\theta_t\}_{t\geq 1}$ are assumed to satisfy $\ell_t(\theta_{t+1}) - \inf_\theta\ell_t(\theta) \leq \alpha^2(\ell_t(\theta_{t}) - \inf_\theta\ell_t(\theta))$. 
They show that convergence is attainable if $\alpha < \nicefrac{\mu}{L}$ and the outer-loop stepsize $\eta$ is sufficiently small depending on $\alpha$. Unfortunately, the $\alpha$-descent framework is loose when using gradient descent and linear approximation, it cannot guarantee convergence for all $k$, in Section~\ref{sec:alpha-descent} we provide a thorough comparison and discussion.
 
Solving problems  (\ref{eq:linear-vi}, \ref{eq:projected-fp}) have also been discussed within approximate dynamic programming~\parencite{bertsekas2012dynamic}, 
where several methods can be viewed in the context of the surrogate loss $\ell_t$.
For example, when $k=1$ and we consider the Bellman policy evaluation operator, then surrogate gradient descent corresponds to the mean-path version of TD(0)~\parencite{sutton1988learning}, meanwhile if $k=+\infty$ then surrogate gradient descent corresponds to the mean-path version of LSPE~\parencite{bertsekas1996temporal} (see \textcite{bertsekas2011approximate} for more).
\textcite{bertsekas2009projected} study the generalization of such approaches beyond dynamic programming and consider the VI~\eqref{eq:linear-vi}.

While the case of $k=1$~(TD(0)), and $k=+\infty$~(LSPE) have been well-studied in reinforcement learning, an intermediate value of $k$ is less understood.~\textcite{pmlr-v202-fellows23a} study the case of taking $k$-gradient steps with non-linear function approxmation under the partially fitted policy evaluation method (PFPE), where it is shown that multiple steps can provably stabilize learning. In the linear function approximation case,~\textcite{wu2025a} provide a refined analysis for PFPE via matrix splitting with emphasis on general stability. 
In contrast, we provide a new analysis with a novel preconditioning perspective, studying the trajectory of surrogate methods in the space of predictions with linear approximation in a general VI setting that includes policy evaluation.\footnote{We emphasize here that $F$ in \eqref{eq:linear-vi} can be non-linear unlike in policy-evaluation.} Moreover, while existing works focused on stability and convergence~\parencite{pmlr-v202-fellows23a, wu2025a}, we investigate the benefit of multiple steps in terms of convergence rates and compute cost.


Outside of dynamic programming and reinforcement learning, approximating fixed points with linear approximation has also been studied under Galerkin approximation see for example~\textcite{krasnosel2012approximate}.

\section{Background and Notation}

\paragraph{Notation.}
We use $\langle x, y\rangle$ to denote the standard inner product on $\reals^n$ and similarly $\|x\|^2 = \langle x,x\rangle$ as the Euclidean norm. For a symmetric positive definite matrix $M$, we use $\|x\|_M^2 = \langle x, M x\rangle$ to denote the weighted Euclidean norm; if $M$ is only positive semi-definite, then $\|x\|_M$ is a seminorm.
We denote the Euclidean projection onto a set $S$ as $\Pi^S$ where the set will be omitted when discussing the projection onto $\mathcal{Z}:= \{\Phi \theta\,:\, \theta \in \mathbb{R}^d\}$. Similarly, $\Pi_M$ will denote the projection under the norm $\|x\|_M$. 
For a matrix $A$, we use $\mathcal{R}(A)$ and $\mathcal{N}(A)$ to denote the range and null space of $A$, respectively. We use $\sigma_{\max}(A)$ and $\sigma_{\min}(A)$ to denote the largest and smallest \emph{non-zero} singular values of $A$. For brevity, we will omit the matrix when discussing the singular values of $\Phi$, $\sigma_{\max} = \sigma_{\max}(\Phi)$ and similarly for $\sigma_{\min}$.
We introduce inner-loop step-size, $\eta_{\mathrm{in}}>0$ in the surrogate optimization to accommodate arbitrary feature scales and support weighted norms $\|x\|_M$. We denote the conditioning of the inner-loop and outer-loop with $\kappa_{\mathrm{in}}=\nicefrac{\sigma_{\max}^2}{\sigma_{\min}^2}$ and $\kappa_{\mathrm{out}} = \nicefrac{L^2}{\mu^2}$ respectively. Given a matrix $A$, we can define its pseudo-inverse  $A^\dag$. We will use  certain properties of $A^\dag$ such as $A A^{\dag} A = A$, $AA^\dag = U_dU_d^\top = \Pi^{\mathcal{R}(A)}$(see \textcite{BjorkNumericalMetho} for details).

The solutions of the VI problem \eqref{eq:linear-vi} can be characterized with respect to $\theta$ or $\mathcal{R}(\Phi)$. 
We will often find one representation convenient depending on context, we summarize these perspectives in Remark~\ref{thm:remark-sol}. 

\begin{remark}\label{thm:remark-sol}
    The following are equivalent:
    \begin{align}
    z_\star \text{ solves }\eqref{eq:linear-vi}
    \; &\Longleftrightarrow \;  z_\star  =\Phi \theta_\star\,, \; \forall \theta_\star\; s.t.\; \Phi^\top F(\Phi \theta_\star) = 0 \notag \\ \;&\Longleftrightarrow\; F(z_\star) \in \mathcal{R}(\Phi)^\perp\,. \notag 
    \end{align}
\end{remark}
\vspace{-1mm}
The proof of this remark can be found in the appendix.
We will make the following assumption on $F$. 

\begin{assumption}\label{assumption:vi}
    $F$ is $L$-Lipschitz $\|F(x)-F(y)\|_M\leq L \|x-y\|_M$ and $\mu$-strongly monotone $\inner{F(x)-F(y)}{x-y} \geq \mu \|x-y\|_M^2$ for any $x,y \in \mathcal{Z}$ and some $\mu > 0$ with respect to the norm $\|\cdot\|_M$. The matrix $M$ will be omitted when $\|\cdot\|_M$ is the Euclidean norm.
\end{assumption}
Such an assumption guarantees that $z_\star$ exists and is unique, as well as, guarantees $z_{t+1} = \Pi(z_t - \eta F(z_t))$ converges for~$\eta <\nicefrac{2\mu}{L^2}$~\parencite{facchinei2003finite}.

\subsection{Projected Equations,  VIs, and TD}\label{sec:td-fp}

A particular application of interest is approximating the solution of high-dimensional fixed point problems with a low-dimensional approximation. Consider a mapping $T: \reals^n \to \reals^n$ that is a contraction in the weighted norm $\|\cdot\|_M$ where $M$ is symmetric and positive definite, then we can approximate its fixed point with a the lower-dimensional approximation over the range of $\Phi$, $z = \Phi \theta$, and consider the projected fixed point problem:
\begin{equation}\label{eq:projected-fp}
    z_\star = \Pi_M T(z_\star).
\end{equation}

The fixed point problem~\eqref{eq:projected-fp} is known as a projected equation~\parencite{bertsekas2012dynamic}. As discussed in \textcite{bertsekas2009projected}, \eqref{eq:projected-fp} is equivalent to a smooth and strongly monotone VI problem. 
In Prop.~\ref{thm:fp-vi} we summarize the important details of this equivalence.

 \begin{proposition}[\parencite{bertsekas2009projected}]\label{thm:fp-vi} Noting $F = \Id - T$, the following are equivalent:
\begin{align}
z_\star \text{ verifies \eqref{eq:projected-fp}}
&\Longleftrightarrow z_\star \text{ is a solution to $\vi(MF, \Phi)$} \notag \\
&\Longleftrightarrow z_\star = \Pi_M(z_\star - \eta F(z_\star)). \notag
\end{align}
Moreover, if $T$ is a $\gamma$ contraction with respect to $\|\cdot\|_M$ then $F$ is $1+\gamma$ Lipschitz and $1-\gamma$ strongly monotone with respect to the same norm.

\end{proposition}

From Prop.~\ref{thm:fp-vi} we might want to consider the iteration $z_{t+1}= \Pi_M(z_t-\eta F(z_t))$ which is known to converge under an appropriate stepsize \parencite{facchinei2003finite}[Thm. 12.1.2]. This update motivates the following weighted norm surrogate loss that encourages $z_{t+1} \approx \Pi_M(z_t-\eta F(z_t))$,
\begin{equation}\label{eq:surr-w}
        \tilde{\ell}_t(\theta) = \tfrac12\|\Phi \theta - \Phi\theta_t + \eta F(z_t)\|_M^2.
\end{equation}
A crucial advantage of $\tilde{\ell}_t$ is that $M$ only appears in the norm and not as a regression target, therefore if $M=\diag(\xi)$ for some probability distribution $\xi$ then we can approximate the loss from samples from $\xi$ or a Markov chain with stationary distribution $\xi$. This simulation approach has been used for solving~\eqref{eq:linear-vi} \parencite{bertsekas2009projected}, in reinforcement learning/approximate dynamic programming~\parencite{nedic2003least,bertsekas2004improved,yu2009convergence}, and in solving linear systems more generally~\parencite{wang2013convergence,wang2014stabilization,bertsekas2012dynamic}.

Fixed points of the form \eqref{eq:projected-fp} are important in the context of approximate dynamic programming where $T(z) = r + \gamma P z$ for some stochastic matrix $P$, discount factor $\gamma$, and reward $r$. In reinforcement learning $T$ is also referred to as the Bellman policy evaluation operator, with a unique fixed point  corresponding to a value function~\parencite{sutton1988learning}.
$T$ is a $\gamma$-contraction with respect to $\|\cdot\|_{\diag(\xi)}$ where $\xi$ is the stationary distribution of $P$~\parencite{bertsekas2012dynamic}.
Approximating the fixed point with linear approximation corresponds to finding what is also known as the TD fixed point and is often written as a root-finding problem (Remark~\ref{thm:remark-sol} with $F=\diag(\xi)(\Id-T)$),
\begin{equation}\label{eq:td-f}
\begin{aligned}
        0 &= \Phi^\top \diag(\xi)F(\Phi\theta_\star) \Longleftrightarrow \\
        &\;\Phi^\top \diag(\xi)(\Id -\gamma P)\Phi \theta_\star = \Phi^\top \diag(\xi)r. 
\end{aligned}
\end{equation}
Similarly, one can consider the TD($\lambda$) fixed point, with $T^{(\lambda)}(z) =r^{(\lambda)}+\gamma P^{(\lambda)}z $ where 
$P^{(\lambda)} = (1-\lambda)\sum_{m=0}^\infty\gamma^m\lambda^m P^{m+1}$ and $r^{(\lambda)} = (\Id-\gamma \lambda P)^{-1}r$. The $\lambda$ parameter allows for a faster contraction, with contraction factor  $\nicefrac{\gamma(1-\lambda)}{1-\gamma \lambda}$, and provides a bias-variance tradeoff (see e.g. \textcite{bertsekas2012dynamic}).

\section{A Geometric Perspective}\label{sec:Dk}

In this section, we provide a new perspective on inexactly solving the inner-loop with $k$ gradient steps and show that it can be viewed as preconditioned gradient descent in prediction space. 
We then show how this view provides a natural metric that adapts to $k$ and unifies analyses between $k=1$ and $k=+\infty$ (exactly solving the inner-loop).

In Prop.~\ref{thm:gd-surr} we show that performing $k$ gradient steps on \eqref{eq:surr} can be viewed as updating the predictions in the direction of $D^k F(z_t)$, where the preconditioner $D^k$ is a polynomial of degree $k$.  
\begin{proposition}\label{thm:gd-surr}
If $\theta_{t+1}$ is produced by taking $k$ gradient descent steps with stepsize $\eta_{\mathrm{in}}$ on \eqref{eq:surr} then
\begin{align}\label{eq:dk-update}
    z_{t+1} = \Phi \theta_{t+1} = z_t - \eta D^k F(z_t)
\end{align}
Where $D^k = \Id - (\Id- \eta_{\mathrm{in}}\Phi \Phi^\top)^k$.
\end{proposition}

\begin{remark}
    For the remainder of the paper we set $\eta_{\mathrm{in}}= 1$ and assume $\sigma^2_{\max} \leq 1$.\footnote{This can always be achieved by normalizing features.} This choice reflects the standard stepsize condition $\eta_{\mathrm{in}} \leq \nicefrac{1}{L}$ where $L$ is the smoothness constant of $\ell_t$. 
\end{remark}

By considering the SVD decomposition of $\Phi = U \Sigma V^T$ we observed that $D^k = U(\Id-(\Id-\Sigma^2)^k U^\top$. 
That is $D^k$ is symmetric, positive semi-definite, and positive definite over the column space of $\Phi$.
Furthermore, we have that the fixed points $z'$ satisfy $F(z') \in \mathcal{N}(D^k) = \mathcal{R}(U_d)^\perp =\mathcal{R}(\Phi)^\perp$, which coincide exactly with the solutions of \eqref{eq:linear-vi} by Remark \ref{thm:remark-sol}. 
Moreover, we have that $\lim_{k\to \infty}D^k = U_d U_d^\top = \Pi^{\mathcal{R}(\Phi)}$, the projection onto the range of $\Phi$.
As expected, exactly solving the inner-loop $k= \infty$, gives the projected gradient method $z_{t+1} = \Pi(z_t -\eta F(z_t))$.
The above discussion can be summarized in the following remark.
\begin{remark}\label{thm:remark} We have the following properties:
\begin{enumerate*}[label=(\roman*)]
    \item  $\frac{\|z\|^2}{\sigma_{\max}(D^k)} \leq \langle z, (D^k)^\dag z\rangle \leq \frac{\|z\|^2}{\sigma_{\min}(D^k)}\,,\;\forall z \in \mathcal{R}(\Phi),
    $
    \item the fixed points of the iteration \eqref{eq:dk-update} are solutions of \eqref{eq:linear-vi},
    \item $\lim_{k\to \infty} D^k = \Pi^{\mathcal{R}(\Phi)}$.
\end{enumerate*}

\end{remark}

\subsection{An adaptive metric}
The update in Prop.~\ref{thm:gd-surr} can be considered as a preconditioned gradient method, usually defined as $z_{t+1} = z_t -\eta M^{-1}F(z_t)$ for a positive definite matrix $M$. Equivalently, such methods can be viewed a generalizations of gradient descent where the Euclidean norm is replaced with the weighted Euclidean norm $\|\cdot\|_M$.
It is therefore natural to study the convergence of such methods under the weighted norm. Despite the preconditioner $D^k$ not being invertible it's pseudo-inverse $(D^k)^{\dag}$ provides a meaningful notion of distance over the column space of $\Phi$ due to Remark \ref{thm:remark}.
Similar to the preconditioned gradient method we consider the semi norm $\|z\|_{\dag_k} = \sqrt{\langle z, (D^k)^\dag z\rangle}$, providing a naturally adaptive metric to measure convergence.
Furthermore, we have that in both extremes
\begin{align}\label{eq:metric-ex}
    \|z\|_{\dag_1} = \|\theta^\dag(z)\|, \quad\|z\|_{\dag_\infty} = \|z\|,
\end{align}
where $\theta^\dag(z)$ denotes the minimal norm solution of the least squares $\theta^\dag(z) \in \arg\min_{\theta}\|\Phi \theta - z\|$.
Therefore the analyses in both extremes collapse to the expected metrics, distance in parameter space when $k=1$ and distance in prediction space when $k=+\infty$. 
This adaptive metric will be shown to facilitate convergence analyses for any $k$ without paying a price on converting to the Euclidean norm.

\subsection{Weighted Euclidean Norm Case}

As discussed in \S~\ref{sec:td-fp}, in some cases we are interested in minimizing the surrogate~\eqref{eq:surr-w} under the weighted norm $\|\cdot\|_M$. Prop.~\ref{thm:gd-surr} can easily by modified in this case to yield the preconditioner $D^k = \Id -(\Id-\Phi\Phi^\top M)^k$, however, $D^k$ may not be symmetric. Furthermore, the associated norm $\|\cdot\|_{\dag_k}$ does not bear the same interpretation at $k=1$ and $k=\infty$ as before \eqref{eq:metric-ex}. Instead, we consider a change of basis with $\tilde{z} = M^{1/2} z$, $\tilde{\Phi} = M^{1/2}\Phi$, and $\tilde{F}(z) = M^{1/2}F(z)$. This change of variables appears naturally due to the observation that $\|y\|_M^2 = \|M^{1/2}y\|^2$, which automatically gives a modified version of Prop.~\ref{thm:gd-surr} with $\tilde{D}^k= \Id -(\Id-\tilde{\Phi}\tilde{\Phi}^\top)^k$. Under this change of basis, and denoting $\|\cdot\|_{\tilde{\dag}_k}$ as the norm using $(\tilde{D}^k)^\dag$, we have $\|\tilde{z}\|_{\tilde{\dag}_1} = \|\theta^\dag(z)\|$ where $\theta^\dag(z) = \arg \min \|\Phi\theta -z\|_M^2$ and is the minimum norm solution, and $\|\tilde{z}\|_{\tilde{\dag}_\infty} = \|z\|_M$.

\section{Convergence}\label{sec:convergence}

In this section we provide our main convergence result along with a lower bound for surrogate gradient descent when $F$ is smooth and strongly monotone. 
Convergence is attained with respect to the semi norm induced by the pseudo-inverse of $D^k$ as discussed in Section~\ref{sec:Dk} and without assuming linear independent features.

Thm.~\ref{thm:conv} proves linear convergence provided the outer-loop stepsize is appropriately chosen.


\begin{theorem}\label{thm:conv} Let $F$ be $L$-Lipschitz and $\mu$-strongly monotone. If $z_{t+1} = \Phi \theta_{t+1}$ where $\theta_{t+1}$ is taken as $k$ gradient steps on $\ell_t(\theta)$~\eqref{eq:surr} and $\eta < \nicefrac{2\mu }{L^2 \sigma_{\max}(D^k)}$ then
\begin{align*}
    \|z_{t+1} -z_\star\|^2_{\dag_k} \leq   \rho\|z_t-z_\star\|^2_{\dag_k}, \quad \rho \in (0,1).
\end{align*}
If $\eta = \nicefrac{\mu}{L^2 \sigma_{\max}(D^k)}$ then $\rho = 1-\frac{1}{\kappa_{\mathrm{out}}}\frac{\sigma_{\min}(D^k)}{\sigma_{\max}(D^k)}$ where
$\tfrac{\sigma_{\min}(D^k)}{\sigma_{\max}(D^k)} = 1-(1-\nicefrac{1}{\kappa_{\mathrm{in}}})^k$.
\end{theorem}



In Thm.~\ref{thm:tight} we provide a lower bound on the rate of surrogate gradient descent showing that the contraction factor in Thm.~\ref{thm:conv} is tight up to a factor $4$.

\begin{theorem}[Tightness of Thm.~\ref{thm:conv}]\label{thm:tight}
There exists a problem instance satisfying the conditions of Thm.~\ref{thm:conv}, and a constant $c>0$ such that  $\forall \eta$ 
\begin{align*}
    \|z_{t} -z_\star\|^2_{\dag_k} \geq  c \cdot \rho_{l}^t \|z_0-z_\star\|^2_{\dag_k}, \qquad \forall t\geq 0
\end{align*}
where $\rho_l :=  1 -\frac{4}{\kappa_{out}}\frac{\sigma_{\min}(D^k)}{\sigma_{\max}(D^k)}$.
\end{theorem}

For the weighted norm loss \eqref{eq:surr-w} we have the following convergence as a direct corollary. As discussed in \S~\ref{sec:Dk} we consider the change of basis $\tilde{z} = M^{1/2} z$, since $M$ is assumed to be positive definite the change of basis does not change the fixed points. 

\begin{corollary}\label{thm:conv-w}
Let $F$ be $L$-Lipschitz and $\mu$-strongly monotone with respect to the norm $\|\cdot\|_M$, where $M$ is symmetric positive definite with $\sigma_{\max}(M) \leq 1$. If $z_{t+1} = \Phi \theta_{t+1}$ where $\theta_{t+1}$ is taken as $k$ gradient steps on $\tilde{\ell}_t(\theta)$~\eqref{eq:surr-w} and $\eta = \nicefrac{\mu }{L^2 \sigma_{\max}(\tilde{D}^k)}$ then
\begin{align*}
    \|\tilde{z}_{t+1} -\tilde{z}_\star\|^2_{\tilde{\dag}_k} \leq  \|\tilde{z}_t-\tilde{z}_\star\|^2_{\tilde{\dag}_k}\big(1- \frac{1}{\kappa_{\mathrm{out}}} \cdot \frac{\sigma_{\min}(\tilde{D}^k)}{\sigma_{\max}(\tilde{D}^k)}\big),
\end{align*}
where $\tilde{z}_t = M^{1/2}z_t$, $\|z\|^2_{\tilde{\dag}_k} = \langle z, (\tilde{D}^k)^\dag z\rangle$ and $\nicefrac{\sigma_{\min}(\tilde{D}^k)}{\sigma_{\max}(\tilde{D}^k)} = \nicefrac{(1-(1- \tilde{\sigma}^2_{\min})^k)}{(1-(1- \tilde{\sigma}^2_{\max})^k)}$, where $\tilde{\sigma}_{\max}^2$ and $\tilde{\sigma}_{\min}^2$ are the maximum and minimum positive singular values of $\Phi^\top M \Phi$.
\end{corollary}

Although the Bellman operator is not a contraction in the Euclidean norm, it is a contraction under the stationary distribution weighted norm \parencite{tsitsiklis1996analysis}. Hence, Cor.~{\ref{thm:conv-w}} helps extend our $k$-step convergence guarantees to the settings of policy evaluation in TD learning settings across all $k \ge 1$.

Below we make a few important remarks.
\paragraph{Unifying $k=1$ and $k=+\infty$.}
Our convergence result unifies both extremes of surrogate gradient descent all without assuming $\Phi$ is full rank.
Furthermore, we recover the expected rates in both cases under the same norms typically used for each situation. When $k=1$ convergence is often measured in the parameter space and corresponds to $\|\cdot\|_{\dag_1}$, while when $k=+\infty$ it is typical to consider the convergence in prediction space i.e. $\|\cdot\|_{\dag_{\infty}}$.

\vspace{-0.5em}
 
\paragraph{Outer-loop stepsize indepdendent of $k$.} Since $\sigma_{\max} \leq 1$ we have $\sigma(D_k) \leq 1$ meaning we can set the outer-loop stepsize to be dependent only on the outer-loop condition number.  
When $k=1$ and $\Phi$ is full rank, it is typical to have the stepsize depend on $\sigma^2_{\min}$ since $\theta_{t+1} = \theta_t -\eta \Phi^\top F(z_t) = \theta_t - \eta g(\theta_t)$ where $g$ is $\sigma^2_{\min} \mu$-strongly monotone. 
By leveraging the strong monotonicity of $F$ we are able to side-step this dependence with careful analysis similar to~\textcite{bhandari18a},\footnote{\textcite{bhandari18a} showed that the stepsize for mean path TD does not need to depend on $\sigma_{\min}$.} but unlike typical analyses we do not require linear independence of the features and we show it holds more generally on the surrogate gradient descent framework for any number of steps $k$.

\vspace{-0.5em}

\paragraph{$k=+\infty$: tight in VIs but loose in projected equations.} 
As shown in Thm.~\ref{thm:tight}, our convergence guarantee is tight for VIs, and in the case of $k=+\infty$ our results recover exactly the known rates and stepsize conditions ($\eta < \nicefrac{2\mu}{L^2}$) for the projected gradient method~\parencite{facchinei2003finite}.
However, when solving problems of the form \eqref{eq:projected-fp} under the variational inequality framework (via Prop.~\ref{thm:fp-vi}) we have that $\nicefrac{\mu}{L^2} = \nicefrac{(1-\gamma)}{(1+\gamma)^2}$, meaning that the maximal $\eta$ could be arbitrarily small as the contraction factor of $T$, $\gamma$, approaches one. However, we know that for $k=+\infty$ and $\eta=1$, $z_{t+1} = \Pi T(z_t)$ which converges linearly.
This mismatch stems from the conversion of the fixed point problem into a more general VI problem whose worst case is more constraining than~\eqref{eq:projected-fp}. It may be possible to refine the analysis to allow for $\eta =1$ when $F=\Id -T$. However, such an improvement would imply that $\eta =1$ is possible when $k=1$ and yet existing analyses of mean path TD (a particular example of \eqref{eq:projected-fp} where $k=1$) require $\eta < \nicefrac{2(1-\gamma))}{(1+\gamma)^2}$.

\subsection{Comparison to $\alpha$-descent}\label{sec:alpha-descent}
\begin{figure}[htbp]
    \centering
    \includegraphics[width=0.75\linewidth]{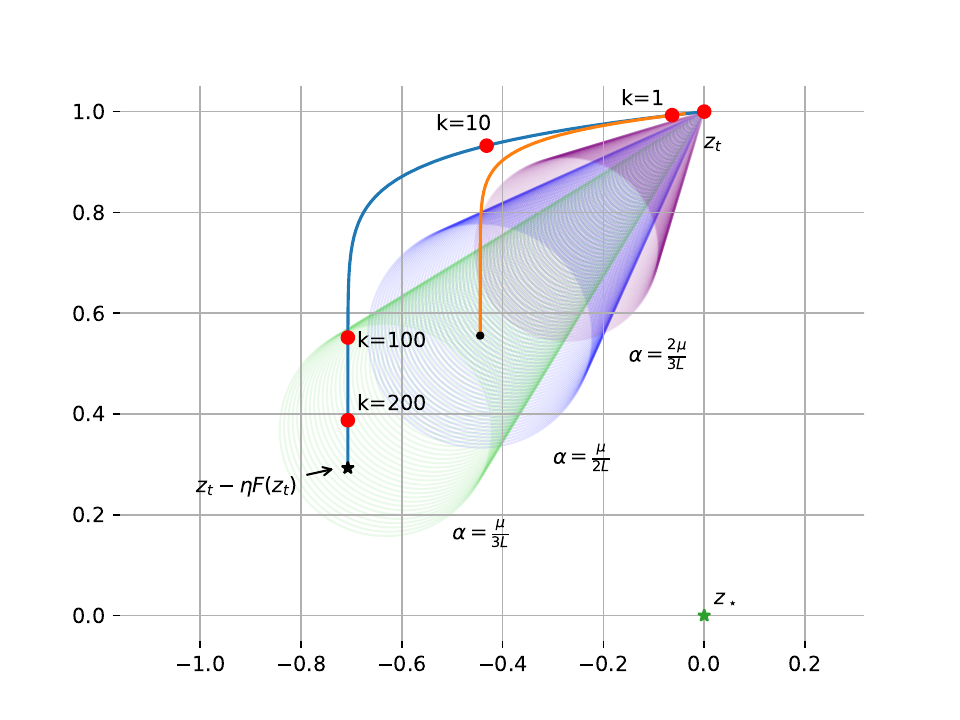}
    \caption{\small A comparison between $\alpha$-descent~\parencite{dorazio2025solving}, and surrogate gradient descent for the  min-max problem $\min_{x} \max_y \nicefrac{x^2}{2} + xy -\nicefrac{y^2}{2}$, where $\Phi = \diag((0.7, 0.3))$ and $z = (x,y)^\top = \Phi \theta$. 
    $\alpha$-descent applies to any trajectory or inner optimization loop  and requires $\alpha < \nicefrac{\mu}{L}$, where $\ell_t(\theta_{t+1}) - \inf \ell_t(\theta)\leq \alpha^2(\ell_t(\theta_t)-\inf\ell_t(\theta))$.   Convergence is attained for sufficiently small $\eta$ depending on $\alpha$.  } 
    \label{fig:alpha_vs_k}
\end{figure}
The convergence of surrogate gradient descent can also be studied under the $\alpha$-descent framework of \textcite{dorazio2025solving} where they prove that for any sequence of $\{z_t = \Phi \theta_t\}_{t \geq 1}$ such that $\ell_t(\theta_{t+1}) - \inf \ell_t(\theta) \leq \alpha^2 ( \ell_t(\theta_{t}) - \inf \ell_t(\theta))$ convergence is attained if $\alpha < \nicefrac{\mu}{L}$ and $\eta$ is small  enough depending on $\alpha$.
In our case we have that $\alpha^2 = (1-\nicefrac{\sigma_{\min}^2}{\sigma_{\max}^2})^k$ the convergence rate of gradient descent on $\ell_t$.
The condition $\alpha < \nicefrac{\mu}{L}$ was also shown to be necessary for convergence but it it can be violated if $k=1$ and $\sigma_{\min}$ is small enough. 
Furthermore, their conditions restrict $\eta$ to be strictly smaller than the $\eta$ we allow for.
Our results, however, do not conflict with those of \textcite{dorazio2025solving}, their results focus on showing linear convergence in the Euclidean distance $\|z_{t}-z_\star\|$ which is not guaranteed under Thm.~\ref{thm:conv}, instead we show that $\|z_{t}-z_\star\|$ is upper bounded by a linearly convergence sequence. Secondly, their results apply to any trajectory of $z_t$ and hence any optimizer applied to the optimization inner-loop while we study the case of applying gradient descent.
In Fig.~\ref{fig:alpha_vs_k} we provide a visual comparison between both works, for a given $\alpha < \nicefrac{\mu}{L}$ and stepsize $\eta$, the $\alpha$-descent condition can be visualized as a neighbourhood around $z_t-\eta F(z_t)$ with radius $\alpha \eta\|F(z_t)\|$.
The region of all admissible $z_{t+1}$ and stepsizes for a given $\alpha$ is a cone.
Surrogate gradient descent will eventually attain any $\alpha$ for sufficiently large $k$ as depicted by the orange line converging to the neighbourhood outlined by $\alpha = \nicefrac{\mu}{2L}$ and the largests allowed stepsize $\eta$. Meanwhile the blue trajectory is for the stepsize $\eta = \nicefrac{\mu}{L}$ set apriori independent of $k$, which is guaranteed to converge for all $k$ by Thm.~\ref{thm:conv}.

\section{Compute-Optimal $k^\star$}\label{sec:optimal_k}

In this section we discuss how to estimate the compute-optimal choice of $k^\star$ given the convergence guarantee of Thm.~\ref{thm:conv} under $\|\cdot\|_{2}$ (and $\|\cdot\|_{M}$). We will also show how it depends on important factors such as outer-loop setup cost $c$, usually associated with data collection and constructing the surrogate $\ell_t$, as well as inner and outer-loop condition numbers. 

 Taking the outer-loop step-size $\eta = \nicefrac{\mu}{L^2}$, we observe that as $k$ increases, the contraction factor, $\rho(k) = 1-\nicefrac{1}{\kappa_{\mathrm{out}}}\cdot(1-(1-\nicefrac{1}{\kappa_{in}})^k)$, improves and approaches $1-\nicefrac{1}{\kappa_{\mathrm{out}}}$. However, the total compute cost to generate $z_t$ also increases.
 To study the tradeoff between the convergence rate and compute cost per iteration we define the optimal number of inner-loop steps $k^\star$ as the one that minimizes the asymptotic average progress per unit time (the time for one inner-loop step).
\begin{definition}
  \label{def:compute-optimal}
  Let $\mathcal{F}(\kappa_{\mathrm{out}},\kappa_{\mathrm{in}})$ denote the set of problem instances that correspond to \eqref{eq:linear-vi}  with condition numbers $\kappa_{\mathrm{out}},\kappa_{\mathrm{in}}$.
  Given a relative setup overhead $c \ge 0$ in the outer-loop, we define the compute-optimal number of inner steps $k^{\star}$ as 
  \begin{equation}
    \label{eq:kstar-def}
    k^\star \;\in\; \arg\min_{k \ge 1} \sup_{\mathcal{F}(\kappa_{\mathrm{out}},\kappa_{\mathrm{in}})} \underset{t\to \infty}{\lim \inf} \Big(\frac{\|z_{t}-z_{\star}\|^2}{\|z_0-z_\star\|^2}\Big)^{\frac{1}{t(c+k)}}\!\!. \!
   \end{equation}
\end{definition}

From the convergence guarantee of Thm.~\ref{thm:conv} we have that $\frac{\|z_{t}-z_{\star}\|^2}{\|z_0-z_\star\|^2} \leq d(k)\rho(k)^t$ for some $k$-dependent constant $d(k)$, therefore $k^\star$ can be estimated by
\begin{equation}
    \label{eq:computecost}
    k^\star  \approx \; \arg\min_{k \ge 1} \; F(k) := \frac{c + k}{-\ln \rho(k)}.
\end{equation}
Where the looseness depends on the lower bound. We provide full details in Prop.\ref{thm:compute-opt-F}. 

First we remark on the importance of the setup cost $c$ which is the relative cost of setting up the inner-loop with respect to an inner loop step (whose bottleneck is usually a gradient computation). In practice $c>0$, however, if $c = 0$ then $F(k)$ is monotonically increasing in $k$ (see Prop.\ref{thm:c_zero}), therefore the optimal $k$ is one. When $c >0$ we have that $F$ is strictly quasi-convex (Def.~\ref{def:quasi-convex}) and has a unique minimizer $k^\star$ (Lemma~\ref{thm:unique_k_opt}) with the best integer valued $k$ as either $\lceil k^\star \rceil$ or $\lfloor k^\star  \rfloor$.
The solution $k^\star$ does not have a closed-form and is characterized by the implicit equation $\frac{d F(k^\star)}{dk} = 0$ and includes the three main parameters $c$, $\kappa_{\mathrm{out}}$, and $\kappa_{\mathrm{in}}$.
However, it can be solved for numerically or estimated using the Lambert-W function, defined as $W(x)$ where $W(x)e^{W(x)}=x$~\parencite{corless1996lambert}. 
The Lambert-W function has several branches $j$, $W_j$, however, we will be concerned with secondary branch $j=-1$ (see e.g.~\parencite{corless1996lambert} for more details).
In Prop.~\ref{thm:optk} we provide lower and upper bounds on $k^\star$ using $W_{-1}$.

\begin{proposition}\label{thm:optk}
   Let $k^\star$ be the minimizer of $F(k)$ given by (\ref{eq:computecost}), then  $ k_l \leq k^\star \leq k_u$,
\begin{align*}
    &k_l := \frac{-W_{-1}\!\left(-e^{-1}(1-\sigma^2_{\min})^c\right)-1}{-\ln (1-\sigma^2_{\min})}-c 
\\
&k_u:= 
\frac{-W_{-1}\!\left(-\gamma\, e^{-\gamma}\, (1-\sigma_{\min}^2)^c\right) - \gamma}{-\ln (1-\sigma^2_{\min})} - c,
\end{align*}
where $\gamma(\kappa_{\mathrm{out}}) = (1-\kappa_{\mathrm{out}}) \ln(1-\nicefrac{1}{\kappa_{\mathrm{out}}}), {\kappa_{\mathrm{out}}}>1$,
and $W_{-1}$ is the secondary branch of Lambert W function.
\end{proposition}

{\renewcommand{\arraystretch}{1.4}
\begin{table*}[h]
\centering
\resizebox{\textwidth}{!}{%
\begin{tabular}{llll}
\toprule
\textbf{Parameter Regime} &   Asymptotic behavior of $k^\star$  & Compute gain $G(k^\star) :=\nicefrac{F(1)}{F(k^\star)}$ & Thm.~Reference\\
\midrule
$c\to \infty$ &   $k^\star \sim  \frac{\log(c)}{-\log(1-\nicefrac{1}{\kappa_{\mathrm{in}}}))}$  & $G(k^\star) \gtrsim \frac{\ln(1-\nicefrac{1}{\kappa_{\mathrm{out}}})}{\ln(1-\nicefrac{1}{\kappa_{\mathrm{out}}\kappa_{\mathrm{in}}})} $ & Prop.~\ref{thm:gain-c} \\
$\kappa_{\mathrm{in}} \to \infty$  & $ \sqrt{2c \kappa_{\mathrm{in}}} \lesssim k^\star \lesssim -(W_{-1}(-\gamma e^{-\gamma})+\gamma) \cdot \kappa_{\mathrm{in}}$  & $G(k^\star)  \gtrsim c+1  $   & Prop.~\ref{thm:lim-sigma}      \\
$\kappa_{\mathrm{out}} \to 1 $          & $\frac{\kappa^{-1}_{\mathrm{out}} (1-(1-\nicefrac{1}{\kappa_{\mathrm{in}}})^{k_l})}{-2\ln(1-\nicefrac{1}{\kappa_{\mathrm{in}}}))} \cdot \ln\ln\frac{1}{1- \kappa^{-1}_{\mathrm{out}}} \lesssim k^{\star} $ & $G(k^\star)  \gtrsim c+1 $    & Prop.~\ref{thm:lim-rho-1}  \\
$\kappa_{\mathrm{out}} \to \infty $          & $k^\star \sim k_\ell$  & $G(k^\star)  \gtrsim \frac{c+1}{-W_{-1}\left(-e^{-1}\left(1-\nicefrac{1}{\kappa_{\mathrm{in}}}\right)^c\right)}$  & Prop.~\ref{thm:lim-rho-0}    \\
\bottomrule
\end{tabular}%
}
\caption{\small Asymptotic limits of $k^\star$ from Prop.~\ref{thm:optk} via the approximation $W_{-1}(x) = \ln(-x)-\ln(-\ln(-x)) + o(1)$ when $x\to 0^{-}$ and $W_{-1}(x) = -1 -\sqrt{2(ex+1)}+ O(ex+1)$ when $x \to -\nicefrac{1}{e}^+$\parencite[(4.18) $\&$ (4.22)]{corless1996lambert}. We have $c =1$ when the setup cost is as expensive as an inner-loop step (usually a gradient computation).}
\label{tab:limits}
\end{table*}}

These bounds and the asymptotic expansion of $W_{-1}$ around 0 and $-1/e$
enable us to characterize the asymptotic behaviour of the solution as we vary the outer-loop cost $c$, and the conditioning of the outer-loop and inner-loop ($\kappa_{\mathrm{out}}$ and $\kappa_{\mathrm{in}}$). Table \ref{tab:limits} summarizes our results.

We observe that as the outer-loop cost grows we expect that $k^\star$ should increase and the compute gain with respect to a single step $G(k^\star) := F(1)/F(k^\star)$ depends on $\sigma_{\min}$. 
A large outer-loop cost has been a strong motivation for surrogate based methods especially in reinforcement learning with an expensive simulator~\parencite{vaswani2021general} or online imitation learning~\parencite{pmlr-v15-ross11a}, our analysis enables for the first time a formal benefit for large $c$ in VIs.

In the minimization case, 
\textcite{lavington2023target} remark on the compute cost savings when $\sigma_{\min}$ decreases,
similarly, we show that as $\kappa_{\mathrm{in}}$ increases to $\infty$ more steps should be taken. A smaller value of $\sigma_{\min}$ results in a worse conditioning of the feature matrix $\Phi$ and slows down the convergence of gradient descent, therefore, progress in the inner-loop provides a significant gain. 

In the case of varying $\kappa_{\mathrm{out}}$ we see that $k^\star$ increases as the conditioning of the outer-loop improves, $\kappa_{\mathrm{out}} \to 1$. For a smaller $\kappa_{\mathrm{out}}$, one full outer-loop iteration ($k = +\infty$) is sufficient to approximately solve the problem, therefore it is not worth setting up another outer-loop.
Interestingly, the value of $\kappa_{\mathrm{out}}$ is often affected by hyperparameters. 
For example, if we add regularization with respect to model predictions then $\kappa_{\mathrm{out}} \downarrow$. 
Similarly, when solving for projected fixed points \eqref{eq:projected-fp} we see that by Prop.~\ref{thm:fp-vi} $\sqrt{\nicefrac{1}{\kappa_{\mathrm{out}}}} = \nicefrac{(1-\gamma)}{ (1+\gamma)}$, therefore as $\gamma\downarrow$ we have that $\kappa_{\mathrm{out}}\downarrow$ and $k^\star$ increases.
In the context of solving for the TD($\lambda$) fixed point, since it is a $\tfrac{\gamma(1-\lambda)}{1-\gamma\lambda}$-contraction, we observe that $\gamma \downarrow$ or $\lambda \uparrow$ implies $k^\star \uparrow$.
However, the suggested growth of $k^\star$ is less sensitive than varying $\kappa_{\mathrm{in}}$.

\section{Experiments}\label{sec:experiments}

To study the behavior of the compute-optimal choice of $k^\star$, we consider min-max optimization and policy evaluation experiments. In our experiments, we demonstrate the trade-off between the outer-loop progress and cost for performing $k$ inner-loop steps. All experiments were run using 4 CPU cores and 96GB RAM per job.

\subsection{Min-max Experiments}\label{sec:minmax}

\begin{figure}[htbp]
   \centering
\begin{subfigure}{.5\linewidth}
  \centering
  \includegraphics[width=\linewidth]{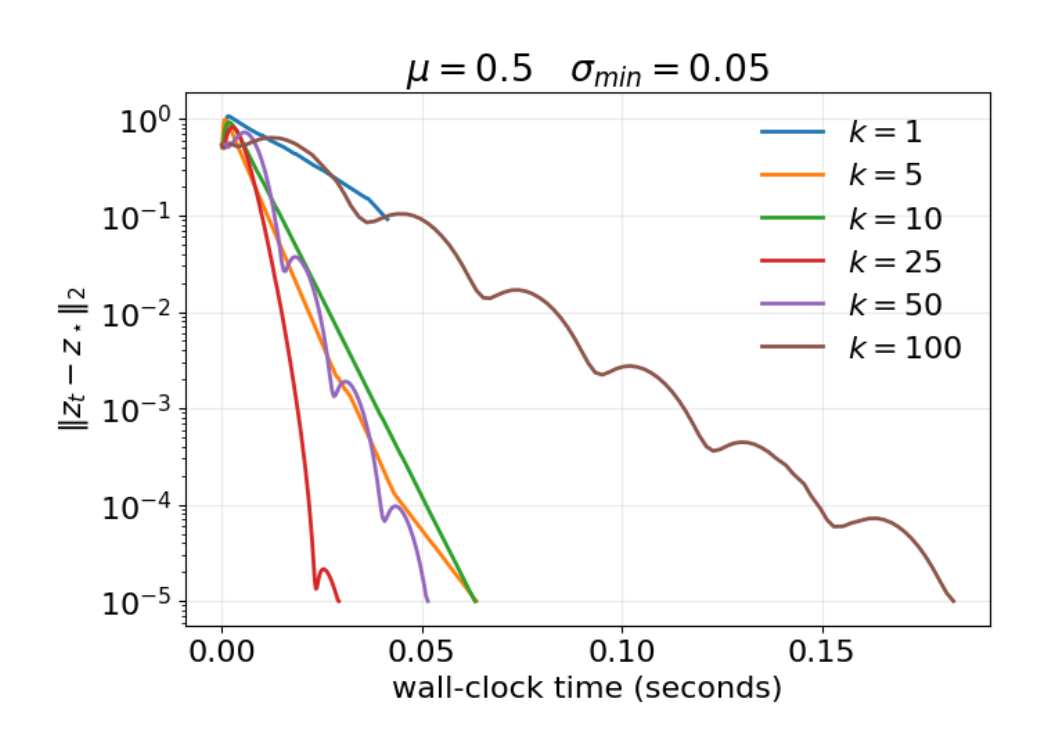}
  \caption{\small Convergence in $\|\cdot\|$.}
  \label{fig:enormgame}
\end{subfigure}\hfill
\begin{subfigure}{.5\linewidth}
  \centering
  \includegraphics[width=\linewidth]{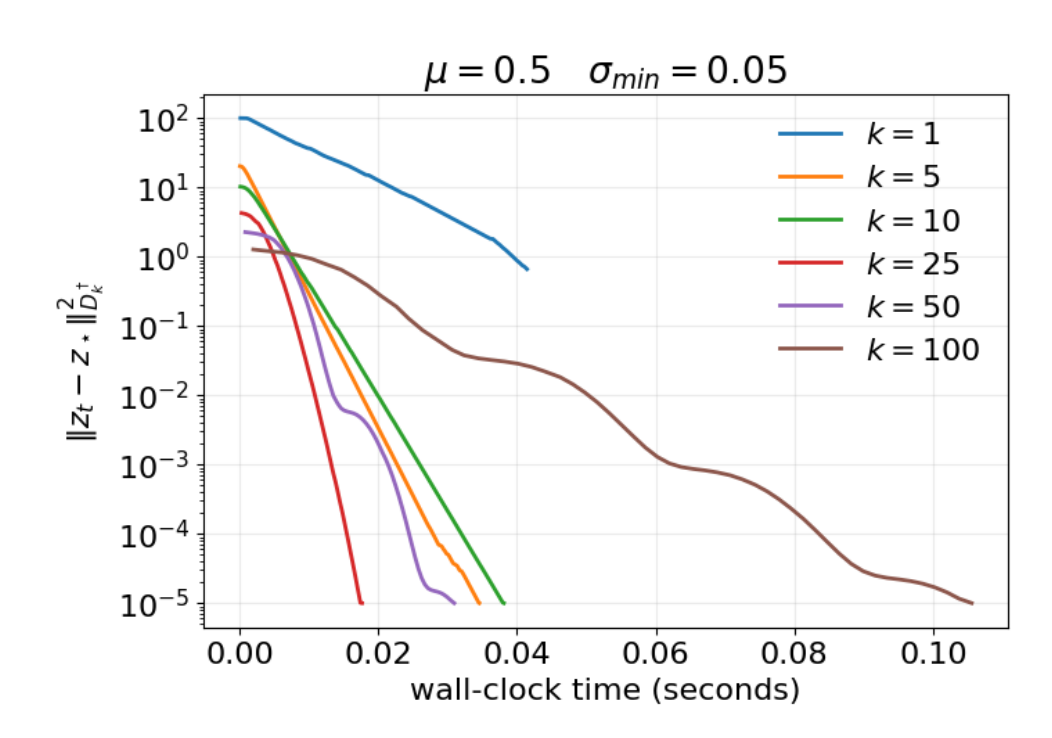}
  \caption{\small Convergence in $\|\cdot\|_{\dag_k}$.}
  \label{fig:dnormgame}
\end{subfigure}
\caption{ \small Convergence of Algorithm \ref{alg:surr} in the min-max game in \S~\ref{sec:minmax} for 1000 outer-loop steps and different inner-loop steps $k$. We observe that intermediate values of $k$ achieve the best performance in terms of wall-clock time.}
\label{fig:minmax_game}
\end{figure}

\begin{figure}[htbp]
   \centering
\begin{subfigure}{.5\textwidth}
  \centering
  \includegraphics[width=1\linewidth]{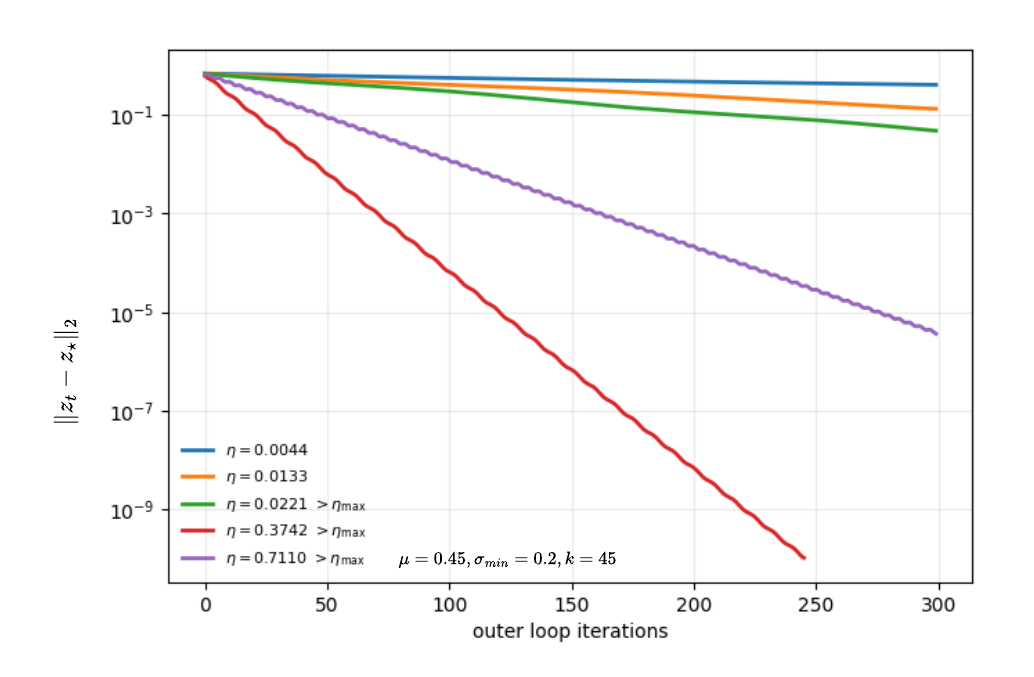}
  \caption{Convergence in Euclidean Norm}
  \label{fig:error_ub}
\end{subfigure}%
\begin{subfigure}{.5\textwidth}
  \centering
  \includegraphics[width=\linewidth]{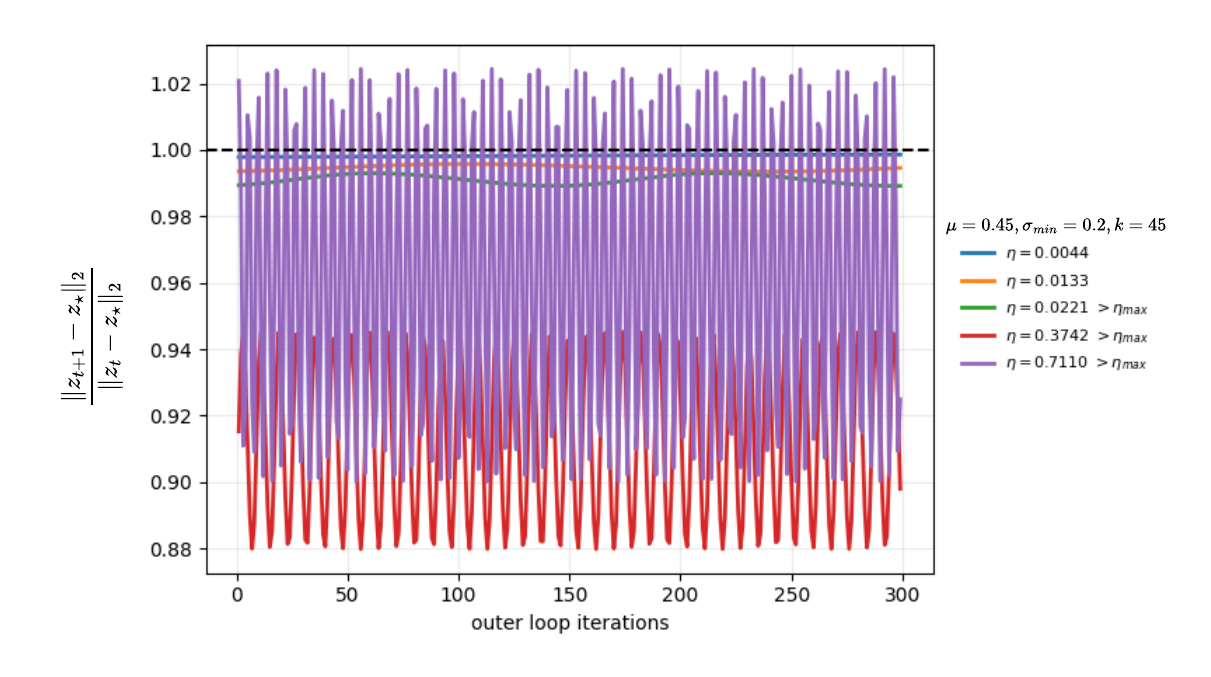}
  \caption{Convergence in $\|\cdot\|_{\dag_k}$.}
  \label{fig:error_ratio}
\end{subfigure}
\caption{Non-monotonic convergence of the $\|z_t-z_\star\|$ in the min-max problem $\min_x \max_y f(x,y) = \nicefrac{\mu x^2}{2}+xy-\nicefrac{\mu y^2}{2}$ for larger stepsizes. 
When $\eta < \eta_{\max}$ where $\eta_{\max}$ satisfies the convergence guarantees of \textcite{dorazio2025solving}[Thm.~3.2] we observe monotonic decrease.
}
\label{fig:k_eta_alpha}
\end{figure}

We consider the classical two-dimensional strongly convex-concave game, $\min \max f(x,y) = \frac{\mu}{2}x^{2}+xy-\frac{\mu}{2}y^2$.
We have in this case 
\[
F(z)=
\begin{bmatrix}
\mu x + y \\
-x + \mu y
\end{bmatrix},
\qquad
z=\begin{bmatrix}
x \\
y \\
\end{bmatrix}.
\]
We have that $F$ is $\sqrt{1+\mu^2}$-Lispschitz and $\mu$ strongly monotone and
take $\Phi = \diag(1,\sigma_{\min})$. Fig.~\ref{fig:minmax_game} shows the distance to $z_\star$ in both the Euclidean and the $\|\cdot\|_{\dag_k}$ norms as a function of wall-clock time for different values of $k$.
We note that as discussed in Section~\ref{sec:alpha-descent} and observed in Fig.~\ref{fig:minmax_game}, our convergence results do not guarantee monotonic decrease in $\|z_t-z_\star\|$ but a decrease in $\|z_t-z_\star\|_{\dag_k}$. 
However, for a sufficiently small $\eta$ and large enough $k$ we would fall under the $\alpha$-descent regime and therefore have monotonic behaviour at a cost of slower convergence as seen in Fig.~\ref{fig:k_eta_alpha}.

\subsection{Policy Evaluation} \label{sec:rl}

To study the effect of $c$, $\kappa_{\mathrm{out}}$, and $\sigma_{\min}$ in policy evaluation in reinforcement learning we consider the TD fixed point problem~\eqref{eq:td-f}. 
We use the 100-state Markov chain from Example 3 in \textcite{Hu_Berts_markov_chains_ex} where the transition probabilities are given as follows: for $i \in [1,98]$  $p(i|i) = 0.1$ and $p(i+1|i) = p(i-1|i) = 0.45$,  for the boundary states $i \in \{0,99\}$ we have $p(i|i) =0.1$, $p(1|0) = 0.9$ and $p(98|99) = 0.9$.
The reward vector is $r(i) = 0.5$ for $i < 89$ and $r(i) = 0.5 + i/30$ for $i\geq 89$.
The features $\Phi \in \reals^{100 \times 30}$ are sampled from an isotropic Gaussian distribution with mean $0$ and variance of 1.

\begin{figure}[htbp]
    \centering
    \includegraphics[width=0.75\linewidth]{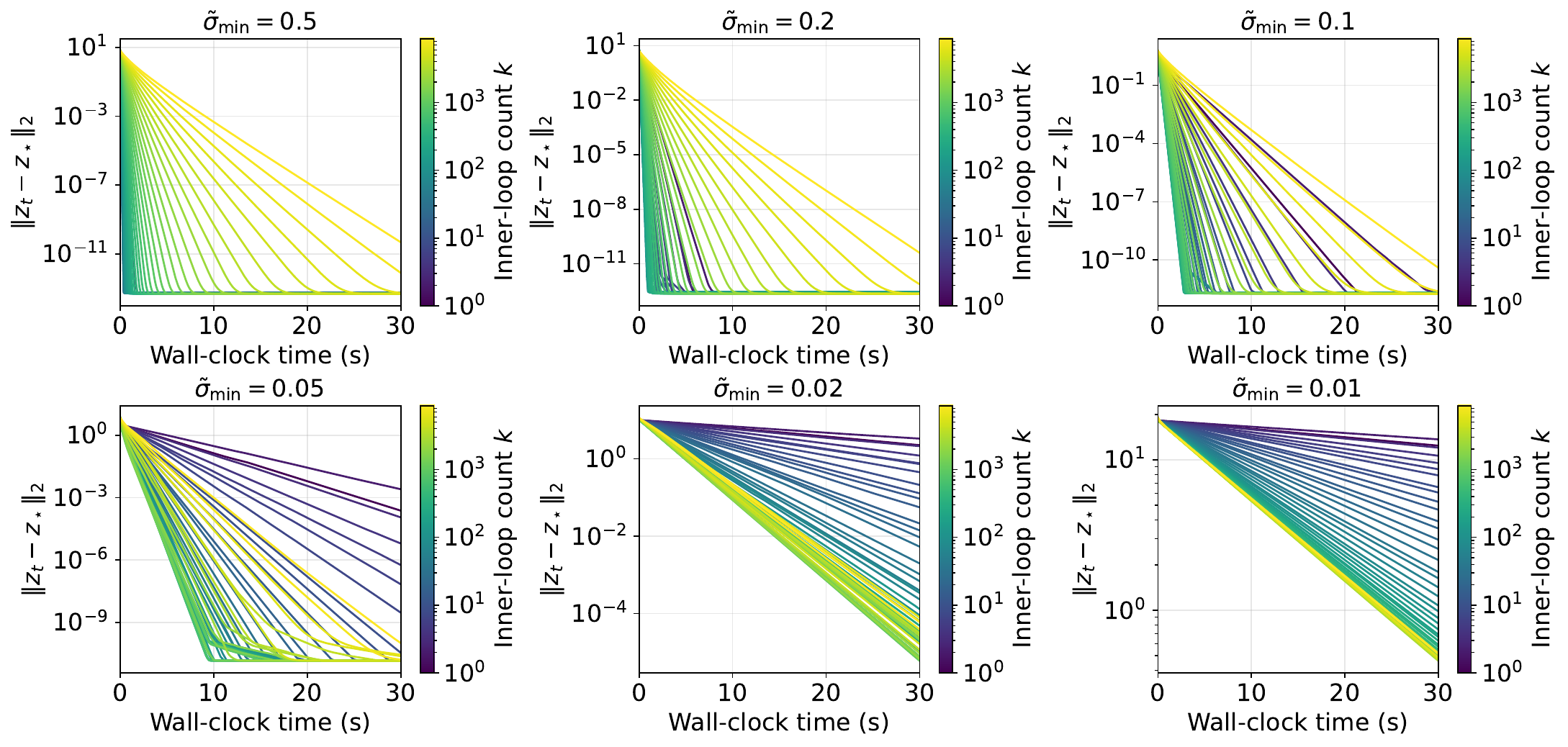}
    \caption{\small Convergence of Algorithm~\ref{alg:surr} on the 100-state chain ($\gamma=0.75$, $\lambda=0$, $30$\,s budget) across inner-loop steps $k$ and feature conditioning $\tilde\sigma_{\min}$. We observe that smaller $\tilde\sigma_{\min}$ favours larger $k$.}
    \label{fig:sigma}
\end{figure}

To observe the effect of poor conditioning in Fig.~\ref{fig:sigma}, we vary the smallest non-zero eigenvalue, $\tilde \sigma_{\min}$, belonging to the spectrum of the weighted feature matrix $M^{1/2}\Phi$, where $M = \text{diag}(\xi)$ and $\xi$ is the chain's stationary distribution. Taking the SVD of $M^{1/2}\Phi = U \Sigma V^\top$, we restrict the (diagonal) values of $\Sigma$ to $[\tilde \sigma_{\min}, 1]$ to control its smallest singular value. 

\begin{figure}[htbp]
    \centering
    \includegraphics[width=0.75\linewidth]{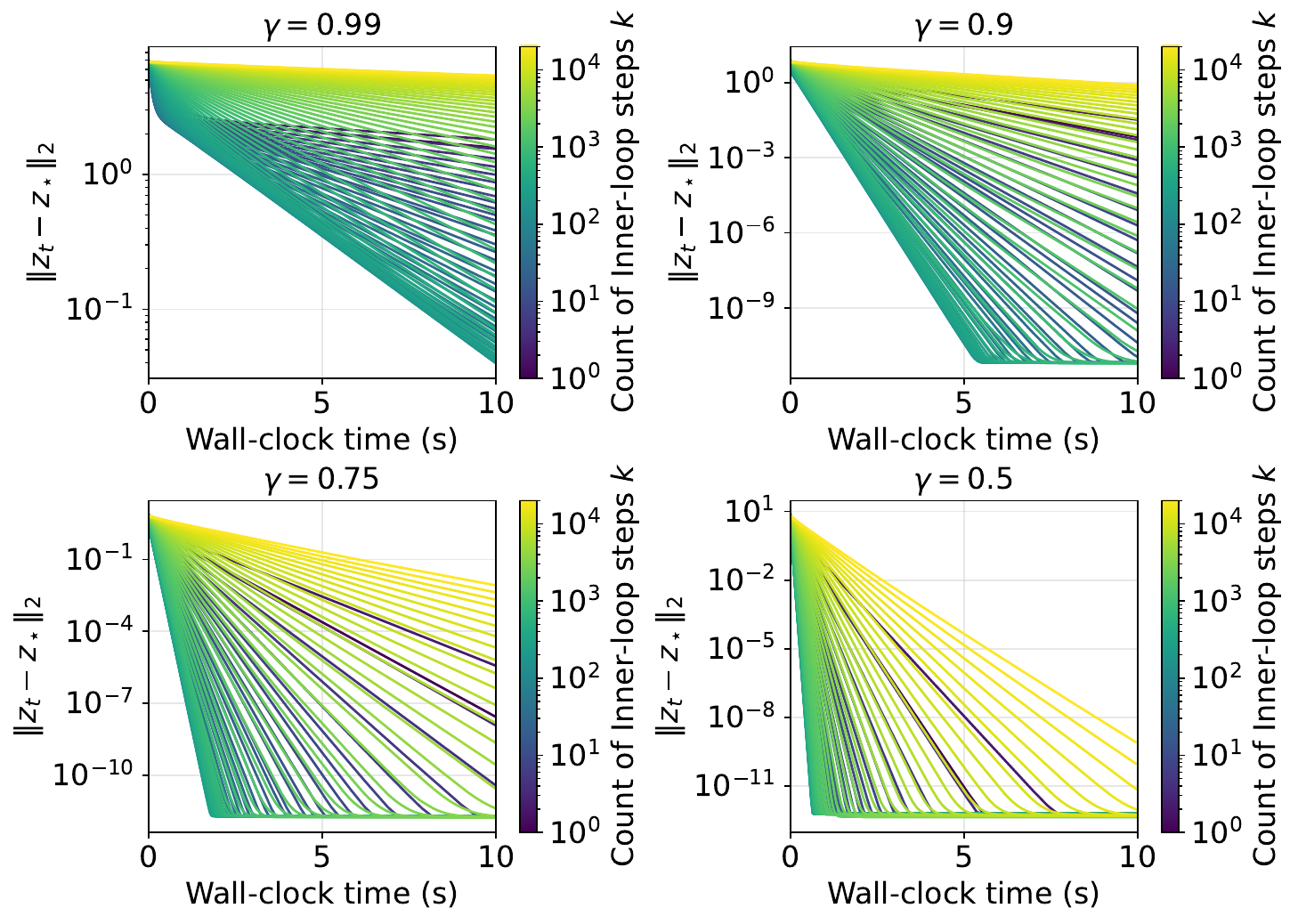}
    \caption{\small Convergence of Algorithm~\ref{alg:surr} on the 100-state chain ($\sigma_{\min}=0.1$, $\lambda=0$, $10$\,s budget) across inner-loop steps $k$ and discount factor $\gamma$. We observe that smaller $\gamma$ favours larger $k$.}
    \label{fig:gamma}
\end{figure}

Similar to the min-max case, we study the effect of varying the number of inner-loop steps $k$ and $\kappa_{\mathrm{out}}$ by changing $\gamma$. Fig.~\ref{fig:gamma} shows that there is an intermediate value of $k$ that best balances the outer-loop convergence and computational cost.  

\begin{figure}[htbp]
    \centering
    \begin{subfigure}[b]{0.48\linewidth}
        \centering
        \includegraphics[width=\linewidth, trim=0 5 0 5, clip]{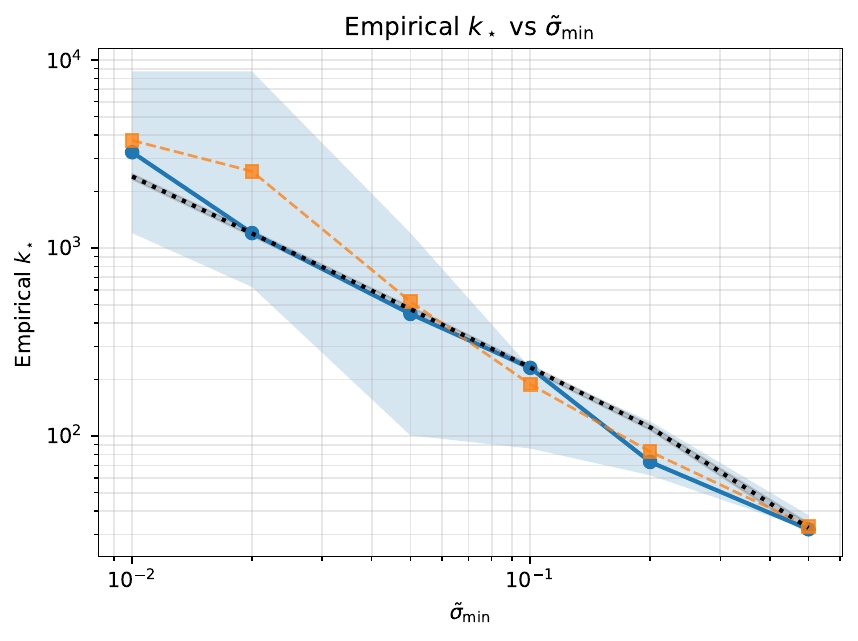}
        \caption{Optimal $k^{\star}$ vs $\sigma_{\min}$.}
        \label{fig:kstar_sigma}
    \end{subfigure}
    \hfill 
    \begin{subfigure}[b]{0.48\linewidth}
        \centering
        \includegraphics[width=\linewidth, trim=0 5 0 5, clip]{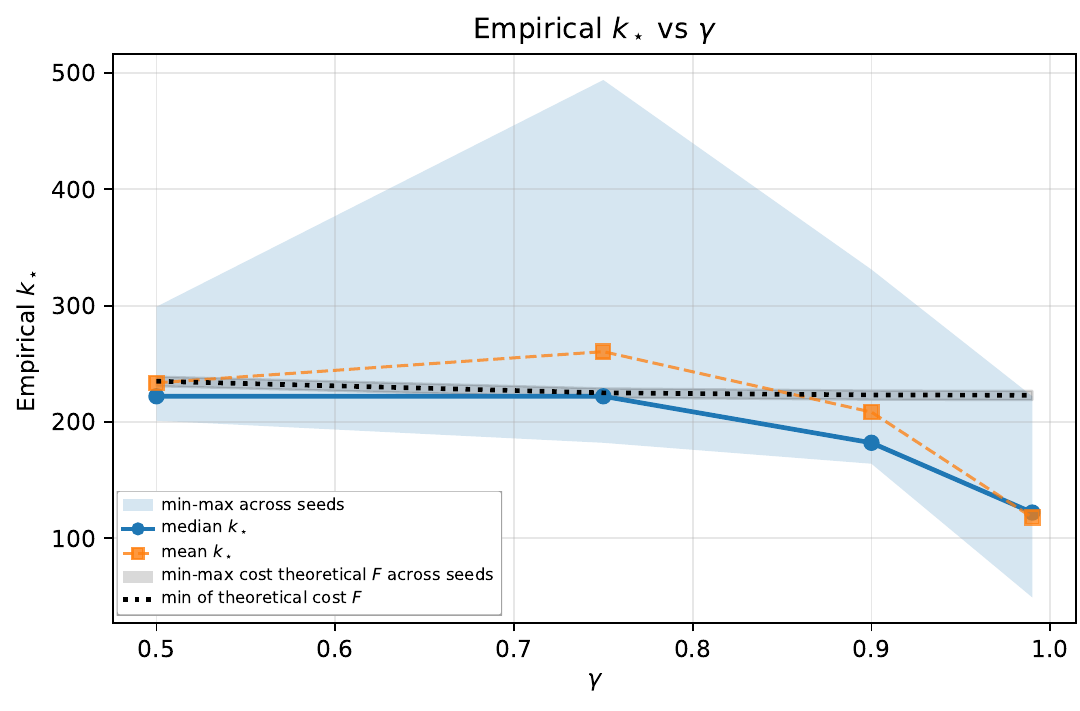}
        \caption{Optimal $k^{\star}$ vs $\gamma$.}
        \label{fig:kstar_gamma}
    \end{subfigure}

    \vspace{1em}
    \begin{subfigure}[b]{0.48\linewidth}
        \centering
        \includegraphics[width=\linewidth, trim=0 5 0 5, clip]{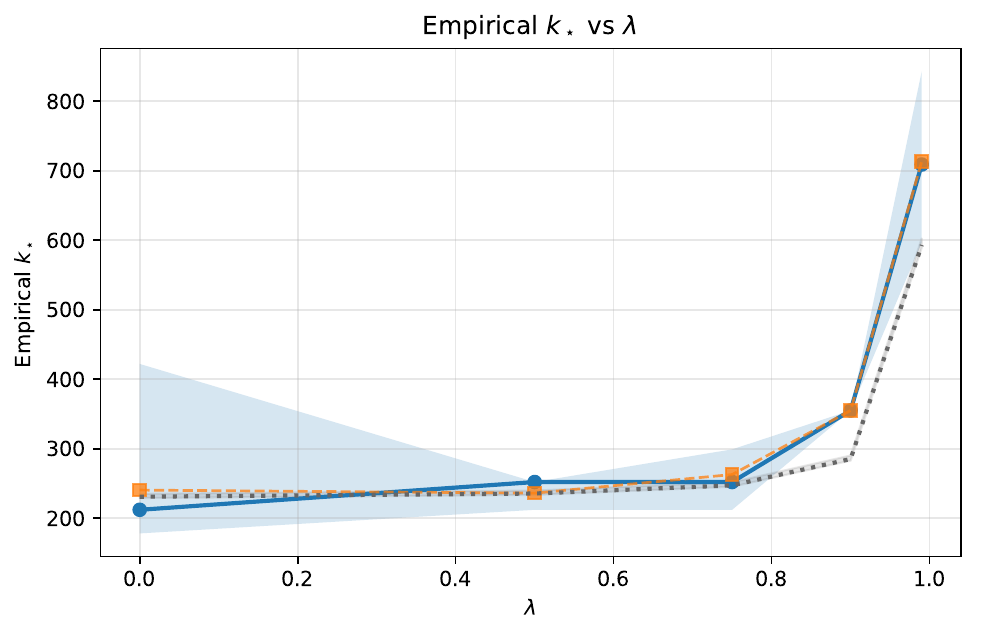}
        \caption{Optimal $k^{\star}$ vs $\lambda$.}
        \label{fig:kstar_vs_lam}
    \end{subfigure}
        \caption{\small Comparison of empirically evaluated optimal number of inner-loop steps $k^{\star}$ against theoretical predictions $k_{\text{theory}}^{\star}$ across problem configurations. Empirical values are selected for each of the 5 seeds by finding the $k$ that minimizes the total cost to reach a target error. We plot the median and mean with the seed min-max band. In each figure one parameter is swept while the others are held fixed:
(a)~$k^\star$ vs $\sigma_{\min}$ at $\gamma=0.75$, $\lambda=0$;
(b)~$k^\star$ vs $\gamma$ at $\sigma_{\min}=0.1$, $\lambda=0$;
(c)~$k^\star$ vs $\lambda$ at $\sigma_{\min}=0.1$, $\gamma=0.75$.}
    \label{fig:kstar_trends}
\end{figure}

We verify the expected relationship established in \S~\ref{sec:optimal_k} between $k^\star$ and the parameters, $\gamma$, $\tilde{\sigma}_{min}$ and $\lambda$, in Figure \ref{fig:kstar_trends}. We compare the plots of the mean and median values of the empirical $k^{\star}$ selected as the value of $k$ that first reaches a target error against the theoretical value of $k^{\star}$ obtained by finding the numerical minimizer of the cost function in Equation \ref{eq:cost}. Fig.~\ref{fig:kstar_sigma} demonstrates clearly that with poor conditioning of the weighted feature matrix, $M^{1/2}\Phi$, or, equivalently as $\tilde{\sigma}_{min}$ decreases, the value of empirical $k^{\star}$ increases.  In Fig.~\ref{fig:kstar_gamma}, we observe that as $\gamma$ decreases, $\kappa_{\mathrm{out}}$ decreases and hence, $k^\star$ increases. In Fig.~\ref{fig:kstar_vs_lam}, we observe that increasing $\lambda$, has the same effect of decreasing $\kappa_{\mathrm{out}}$ as the TD($\lambda$) contraction tightens and hence, increasing $k^{\star}$.

\begin{figure}[htbp]
    \centering
    \includegraphics[width=0.75\linewidth]{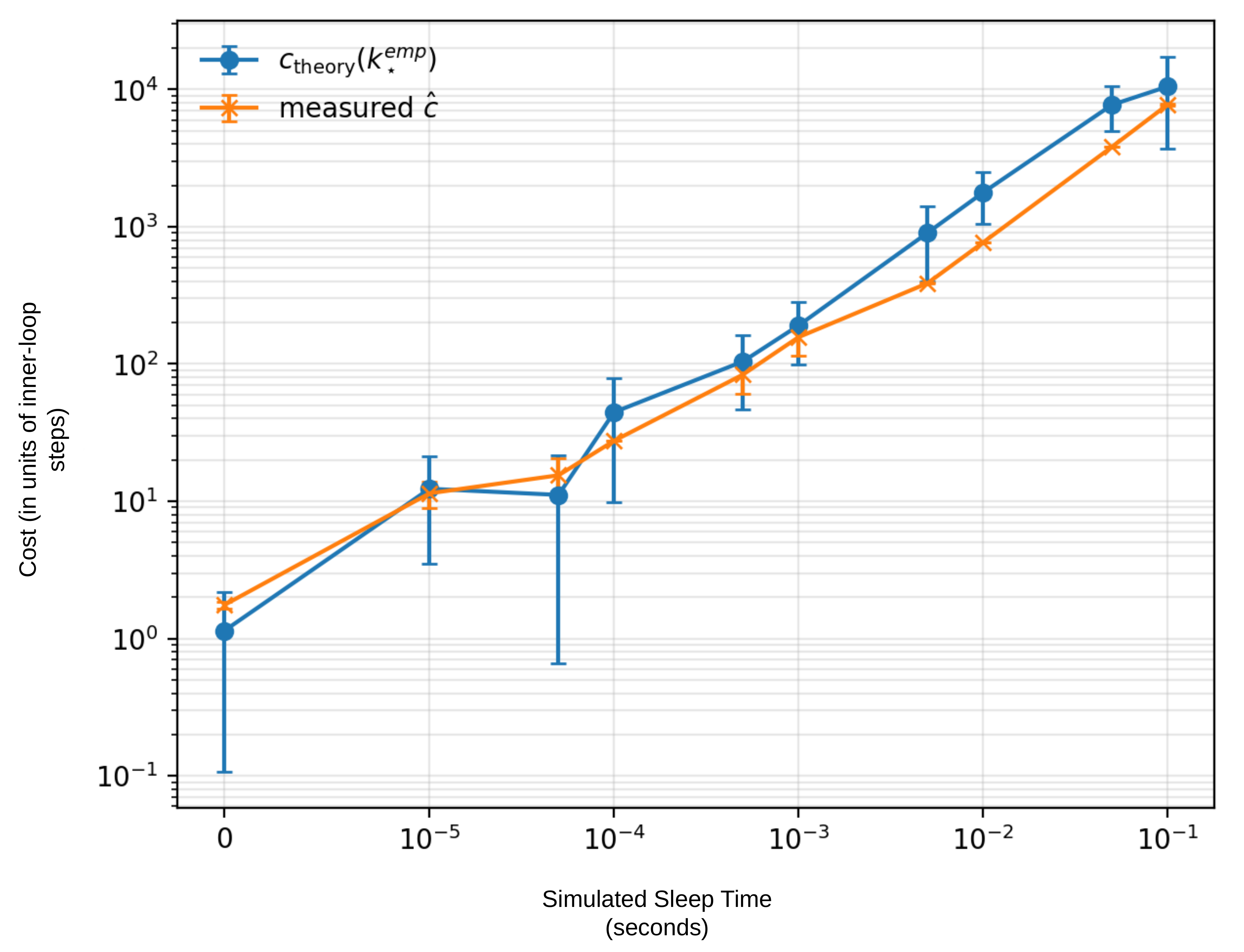}
    \caption{\small Validation of our compute cost function in Equation \ref{eq:computecost} across different simulated outer-loop overhead. The measured relative setup cost, $\hat{c}$, is obtained by taking the ratio of the average outer-loop time to the average inner-loop time. The $c_{theory}(k^\star_{\text{emp}})$ is calculated by numerically finding the minimizer of $F(k)$ from Equation \ref{eq:cost} where a $k^\star_{\text{emp}}$ is empirically determined by selecting the $k$ that attains the smallest final error, $\|z_t - z_{\star}\|_2$, after a wall-clock budget of $10$\,s per run. The figure plots the mean over 5 seeds and error bars show $\pm$1 standard deviation. }
    \label{fig:cost}
\end{figure}

We analyze our cost model $F(k)$ by introducing per-iteration delays to simulate outer-loop overhead across four orders of magnitude. As shown in Fig.~\ref{fig:cost}, the measured relative setup cost $\hat{c}$ aligns closely with the theoretical cost $c_{\text{theory}}(k^\star_{\text{emp}})$ recovered from the stationarity condition $F'(k^\star_{\text{emp}}) = 0$, where $k^\star_{\text{emp}}$ is best $k$ observed empirically. This agreement across all overhead regimes confirms that wall-clock time measurements reliably predict the compute-optimal inner-loop steps $k^\star$.

\section{Conclusion}
Surrogate gradient descent has been instrumental in scaling up methods, yet our understanding of the interplay between the number of gradient steps and efficiency is limited.
In this work we provide a general convergence result that adapts to any $k$ and enables us to derive insight on how the compute-optimal $k^\star$ varies for different parameters such as outer-loop cost and the outer and inner-loop condition numbers. 
Empirically, we observe in policy evaluation there is an important relationship between $k^\star$, $\gamma$, and $\sigma_{\min}$.
Our results suggest interesting directions for future work, such as using different outer-loop and inner-loop methods to improve the dependency on $\kappa_{\mathrm{out}}$ and $\kappa_{\mathrm{in}}$ respectively.




\newpage 
\printbibliography

\appendix
\newpage
\setcounter{secnumdepth}{2}
\setcounter{section}{0}
\renewcommand{\thetheorem}{\thesection.\arabic{theorem}}
\section{Technical appendices and supplementary material}
{
\renewcommand{\thetheorem}{\ref{thm:remark-sol}}
\begin{remark}
    The following are equivalent:
    \begin{enumerate}[label=(\roman*)]
        \item $z_\star$ is a solution  of \eqref{eq:linear-vi}
        \item $z_\star  =\Phi \theta_\star$ for any $\theta_\star$ such that $\Phi^\top F(\Phi \theta_\star) = 0$
        \item $F(z_\star) \in \mathcal{R}(\Phi)^\perp$.
    \end{enumerate}
\end{remark}
}
\begin{proof}
    (i) $\Leftrightarrow$ (ii) :
For all $\theta_\star$ such that $z_\star = \Phi \theta_\star$ it holds
\begin{align*}
    &\quad\langle F(z_\star), z-z_\star\rangle \geq 0 \quad \forall z \in \mathcal{Z}\\
    &\Leftrightarrow \langle  F(\Phi\theta_\star), \Phi \theta -\Phi\theta_\star\rangle \geq 0 \quad \forall\theta \in \reals^d \\
    &\Leftrightarrow \langle \Phi ^\top  F(\Phi\theta_\star), \theta -\theta_\star\rangle \geq  0 \quad\forall\theta \in \reals^d \\
    &\Leftrightarrow \Phi ^\top F(\Phi\theta_\star) = 0
\end{align*}
(ii) $\Leftrightarrow$ (iii):
\begin{align*}
    \Phi ^\top F(\Phi\theta_\star) = 0 
    \Leftrightarrow F(z_\star) \in \mathcal{N}(\Phi^\top) = \mathcal{R}(\Phi)^\top.
\end{align*}
The last inequality follows from a fundamental result in linear algebra where for any matrix $A$ we have $\mathcal{N}(A^\top)= \mathcal{R}(A)^\top$.
\end{proof}

{
\renewcommand{\thetheorem}{\ref{thm:fp-vi}}
    \begin{proposition}[\parencite{bertsekas2009projected}]
    The following are equivalent:
    \begin{enumerate}[label=(\roman*)]
        \item $z_\star$ is a fixed point of \eqref{eq:projected-fp},
        \item $z_\star$ is a solution to $\vi(MF, \mathcal{Z})$ where $F = \id -T$,
        \item $z_\star = \Pi_M(z_\star - \eta F(z_\star))$.
\end{enumerate}
Moreover, if $T$ is an $\gamma$ contraction with respect to $\|\cdot\|_M$ then $F$ is $1-\gamma$ strongly monotone and $1+\gamma$ smooth with respect to the same norm.
\end{proposition}
}
\begin{proof}
Note that $\nabla_z \|z-y\|^2_M = 2M(z-y)$ since $M$ is symmetric. 
We also denote $N_{\mathcal{Z}}(z) = \{g: \langle g, y-z\rangle \leq 0 \quad \forall y \in \mathcal{Z}\}$ as the normal cone of $\mathcal{Z}$ at $z$.

    (i) $\Leftrightarrow$ (ii) : 
        \begin{align*}
    z_\star = \Pi T(z_\star) &\Leftrightarrow z_\star = \arg \min_{z\in \mathcal{Z}} \|z - T(z_\star)\|^2_M \\
    &\Leftrightarrow \nabla \|z-T(z_\star)\|^2_M \big|_{z=z_\star} \in -N_{\mathcal{Z}}(z_\star) \\
    &\Leftrightarrow 2M(z_\star -T(z_\star)) \in -N_{\mathcal{Z}}(z_\star) \\
    &\Leftrightarrow \langle M(z_\star -T(z_\star)), z-z_\star\rangle \geq 0 \quad \forall z \in \mathcal{Z}
\end{align*}

    (ii) $\Leftrightarrow$ (iii):
\begin{align*}
    z_\star = &\Pi_M(z_\star - \eta F(z_\star)) \Leftrightarrow  z_\star = \arg \min_{z\in \mathcal{Z}} \|z - z_\star +\eta F(z_\star)\|^2_M \\
    &\Leftrightarrow  \nabla \|z-z_\star + \eta F(z_\star)\|^2_M \big|_{z=z_\star} \in -N_{\mathcal{Z}}(z_\star)  \\
    &\Leftrightarrow \eta 2MF(z_\star) \in -N_{\mathcal{Z}}(z_\star) \\
    &\Leftrightarrow \langle M F(z_\star), z -z_\star\rangle \geq 0 \quad \forall z \in \mathcal{Z}.
\end{align*}

It remains to show that if $T$ is an $\gamma$ contraction then $F$ is strongly monotone. The result follows immediately from \textcite{bertsekas2009projected}[Prop.~1]. We include the steps below for completeness.
\begin{align*}
    \langle F(x) - F(y)&, x-y\rangle_M \\
    &= \langle x- y -(T(x) - T(y)), x-y\rangle_M \\
    &= \|x-y\|_M^2 - \langle T(x)-T(y), x-y\rangle_M \\
    &\geq \|x-y\|_M^2 - \|T(x)-T(y)\|_M\|x-y\|_M\\
    &\geq (1-\gamma)\|x-y\|_M^2.
\end{align*}
\end{proof}



{
\renewcommand{\thetheorem}{\ref{thm:gd-surr}}
\begin{proposition}
If $\theta_{t+1}$ is produced by taking $k$ gradient descent steps with stepsize
$\eta_{\mathrm{in}}$ on \eqref{eq:surr} then
\[
z_{t+1} = \Phi \theta_{t+1} = z_t - \eta D^k F(z_t)
\]
Where $D^k = \Id - (\Id- \eta_{\mathrm{in}}\Phi \Phi^\top)^k$.
\end{proposition}
}

\begin{proof}
    We proceed by induction, for $k=1$ we have that
    \begin{align*}
        z_{t+1} &= \Phi(\theta_{t+1})\\
        &= \Phi( \theta_t -\eta_{\mathrm{in}}\nabla \ell_t(\theta_t))\\
        &= \Phi(\theta_t -\eta_{\mathrm{in}}\eta \Phi^\top F(z_t))\\
        &= z_t - \eta\, \eta_{\mathrm{in}}\Phi\Phi^\top F(z_t)\\
        &= z_t - \eta D^1 F(z_t).
    \end{align*}
Now assume it holds for any $k$, and denote $\theta_{t}^k$ as the parameter after taking $k$
gradient descent steps with stepsize $\eta_{\mathrm{in}}$. Letting $z_{t+1} = \Phi \theta_t^{k+1}$,
and $F_t =\eta F(z_t)$ we have
\begin{align*}
    z_{t+1} &= \Phi \theta_t^{k+1} = \Phi (\theta_t^k - \eta_{\mathrm{in}}\nabla \ell_t(\theta_t^k))\\
    &= z_t - D^k F_t -\eta_{\mathrm{in}}\Phi\Phi^\top \left(\Phi \theta_t^k- \Phi\theta_t +F_t \right)\\
    &= z_t - D^k F_t -\eta_{\mathrm{in}}\Phi\Phi^\top \left(z_t-D^k F_t - z_t +F_t \right)\\
    &= z_t - D^k F_t +\eta_{\mathrm{in}}\Phi\Phi^\top \left(D^k F_t -F_t \right)\\
    &= z_t - F_t +(\Id-\eta_{\mathrm{in}}\Phi \Phi^\top)^kF_t -\eta_{\mathrm{in}}\Phi\Phi^\top \left((\Id-\eta_{\mathrm{in}}\Phi \Phi^\top)^kF_t\right)\\
    &= z_t - F_t +(\Id-\eta_{\mathrm{in}}\Phi \Phi^\top)^{k+1}F_t\\
    &= z_t - \eta D^{k+1}F(z_t).
\end{align*}
\end{proof}

{
\renewcommand{\thetheorem}{\ref{thm:conv}}
\begin{theorem}Let $F$ be $L$-Lipschitz and $\mu$-strongly monotone. If $z_{t+1} = \Phi \theta_{t+1}$ where $\theta_{t+1}$ is taken as $k$ gradient steps on $\ell_t(\theta)$~\eqref{eq:surr} and $\eta < \nicefrac{2\mu }{L^2 \sigma_{\max}(D^k)}$ then
\begin{align*}
    \|z_{t+1} -z_\star\|^2_{\dag_k} \leq   \rho\|z_t-z_\star\|^2_{\dag_k}, \quad \rho \in (0,1).
\end{align*}
If $\eta = \nicefrac{\mu}{L^2 \sigma_{\max}(D^k)}$ then $\rho = 1-\frac{1}{\kappa_{\mathrm{out}}}\frac{\sigma_{\min}(D^k)}{\sigma_{\max}(D^k)}$ where
$\tfrac{\sigma_{\min}(D^k)}{\sigma_{\max}(D^k)} = 1-(1-\nicefrac{1}{\kappa_{\mathrm{in}}})^k$.
\end{theorem}
}
\begin{proof}
    \begin{align*}
        \|z_{t+1} &-z_\star\|^2_{\dag_k} = \|z_t -\eta D^k F(z_t)-z_\star + \eta D^k F(z_\star)\|^2_{\dag_k}\\
        &= \|z_t-z_\star\|^2_{\dag_k} -2\eta (F(z_t)-F(z_\star))^\top (D^k)^\top (D^k)^\dag (z_t -z_\star) \\
        &+ \eta^2\|D^k (F(z_t)-F(z_\star))\|^2_{\dag_k}\\
        &= \|z_t-z_\star\|^2_{\dag_k} -2\eta (F(z_t)-F(z_\star))^\top (D^k)^\top (D^k)^\dag (z_t -z_\star) \\
        &+ \eta^2\|F(z_t)-F(z_\star)\|^2_{D^k}\\
        &\leq\|z_t-z_\star\|^2_{\dag_k} -2\eta (F(z_t)-F(z_\star))^\top D^k (D^k)^\dag (z_t -z_\star) \\
        &+ \eta^2 L^2 \sigma_{\max}(D^k)\| z_t- z_\star\|^2 \\
        &\leq \|z_t-z_\star\|^2_{\dag_k} -2\eta \mu \|z_t -z_\star\|^2 + \eta^2 L^2 \sigma_{\max}(D^k)\| z_t- z_\star\|^2\\
        &\overset{\eta < \nicefrac{2\mu }{L^2 \sigma_{\max}(D^k)}}
        \leq \|z_t-z_\star\|^2_{\dag_k} \\
        &-\sigma_{\min}(D^k)\underbrace{\left(2\eta \mu - \eta^2 L^2 \sigma_{\max}(D^k)\right)}_{> 0}\| z_t- z_\star\|^2_{\dag_k}\\
        &\overset{\eta = \nicefrac{\mu}{L^2 \sigma_{\max}(D^k)}}{=} \|z_t-z_\star\|^2_{\dag_k}\left(1-\frac{\mu^2}{L^2} \frac{\sigma_{\min}(D^k)}{\sigma_{\max}(D^k)} \right).
    \end{align*}
The third equality follows from the identity $D^k (D^k)^\dag D^k = D^k$. The first inequality follows by smoothness, while the second inequality follows by strong monotonicity and by the fact that $D^\dagger D z = \Pi^{\mathcal{R}(D)}(z) = \Pi^{\mathcal{R}(\Phi)}(z) =z$.
\end{proof}

{
\renewcommand{\thetheorem}{\ref{thm:tight}}
\begin{theorem}[Tightness of Thm.~\ref{thm:conv}] For $ $,
There exists a problem instance satisfying the conditions of Thm.~\ref{thm:conv}, an initialization and a constant $c>0$ such that  $\forall \eta$ 
\begin{align*}
    \|z_{t} -z_\star\|^2_{\dag_k} \geq  c \cdot \rho_{l}^t \|z_0-z_\star\|^2_{\dag_k}, \qquad \forall t\geq 0
\end{align*}
where $\rho_l :=  1 -\frac{2}{\kappa_{out}}\frac{\sigma_{\min}(D^k)}{\sigma_{\max}(D^k)}$.
\end{theorem}
}

\begin{proof}
Let $z=(x_1,x_2,y)^\top$ and $\Phi=\mathrm{diag}(\sigma_{\min},1,1)$ with $\kappa_{\mathrm{in}}=\nicefrac{1}{\sigma^2_{\min}}$ and $\eta_{\mathrm{in}}=1$. Consider the game
\[
\min_{x_1,x_2}\max_y\, f(x_1,x_2,y)=\frac{\mu}{2}(x_1^2+x_2^2)+x_2y-\frac{\mu}{2}y^2 .
\]
The operator of the game, $F(z)=A(z-z_{\star})$, is given by
\[
A=\begin{pmatrix}\mu &0 &0 \\ 0& \mu & 1\\ 0&-1 & \mu\end{pmatrix}\,,
\] 
and $z^*=0$.
Since $A-\mu I$ is skew-symmetric, $\langle F(z)-F(z'),z-z'\rangle=\mu\|z-z'\|^2$, and since
$A^\top A=(1+\mu^2)I=L^2I$, $\|F(z)-F(z')\|=L\|z-z'\|$. Hence $F$ is $\mu$-strongly monotone
and $\sqrt{1+\mu^2}$-Lipschitz. As $\Phi$ is invertible, $\mathcal{Z}=\mathbb{R}^2$ and $z_\star=0$ is the
unique solution of~\eqref{eq:linear-vi}.
From $\Phi\Phi^\top=\mathrm{diag}(\sigma_{\min}^2,1,1)$ and
$D_k=I-(I-\Phi\Phi^\top)^k$ we obtain
$D_k=\mathrm{diag}\big(\sigma_{\min}(D_k),1,1\big)$, where
$\sigma_{\min}(D_k)=1-(1-1/\kappa_{\mathrm{in}})^k\in(0,1]$ and $\sigma_{\max}(D_k)=1$. In this case, $D_k$ is invertible, so $(D_k)^\dagger=D_k^{-1}=\mathrm{diag}\big(1/\sigma_{\min}(D_k),1,1\big)$.

By Prop.\ref{thm:fp-vi}, the update $z_{t+1}-z_{\star} = (I- \eta D_k A) (z_{t}-z_{\star})$ gives,

\[
    z_{t+1}-z_{\star} = M(z_t-z_{\star}) = \begin{pmatrix} 
    1-\eta \mu \sigma_{\min}(D_k) &0 &0 \\
    0& 1-\eta \mu & -\eta \\ 
    0&\eta  & 1-\eta \mu 
    \end{pmatrix} (z_t-z_{\star}).
\]
Let us now call $M = \begin{pmatrix} 
     1-\eta \mu & -\eta \\ 
    \eta  & 1-\eta \mu 
    \end{pmatrix}$. This matrix is diagonalizable and its determinant is $1 - 2 \eta \mu + \eta^2(1+\mu^2) > 0 $. Since $\text{tr}(M)^2 - 4 \det(M) = -4\eta^2 $ we have that $M$ has two complex conjugates eigenvalues $\lambda$ and $\bar \lambda$ such that $|\lambda|^2 = 1 - 2 \eta \mu + \eta^2(1+\mu^2)$. Thus, noting $z_t = (x^{(t)}_1,x^{(t)}_2, y^{(t)})$ we have 
    \begin{align}
        \|z_{t}-z_{\star}\|^2
        &= ((x^{(t)}_1)^2 + (x^{(t)}_2)^2 + (y^{(t)})^2\\
        &= (x_1^{(0)}(1-\eta \mu\sigma_{\min}(D_k))^t)^2
        + \| A^t \begin{pmatrix}
            x^{(0)}_2\\ y^{(0)})
        \end{pmatrix}\|^2\\
        &\geq \max (x_1^{(0)}(1-\eta \mu\sigma_{\min}(D_k))^t)^2
        , \| A^t\begin{pmatrix}
            x^{(0)}_2\\ y^{(0)}))
        \end{pmatrix}\|^2)
    \end{align}
    Now, let us notice that for $A^t \to 0$, we need at least $\eta < \frac{\mu}{(1+\mu^2)}$ because otherwise $|\lambda|^2 = 1 - 2 \eta \mu + \eta^2(1+\mu^2) \geq 1$. Otherwise, since $A$ has $\lambda$ and $\bar \lambda$ for eigenvalues we have that for any non zero $\begin{pmatrix}
            x^{(0)}_2\\ y^{(0)}))
        \end{pmatrix}$ we have that $A^t\begin{pmatrix}
            x^{(0)}_2\\ y^{(0)}))
        \end{pmatrix}$ is uniformly bounded away from zero and thus $\|z_t-z^\star\|$ would not converge to $0$.
    Thus we can now restrict ourselves to $\eta <\frac{2\mu}{(1+\mu^2)}$. In that case, we have that
    \begin{equation}
            1-\eta \mu\sigma_{\min}(D_k)
        > 1-\frac{2\mu^2}{1+\mu^2}\sigma_{\min}(D_k)
    \end{equation}
    Which leads in the end that for any initialization such that $x_1^{(0)} \neq 0$ and $\begin{pmatrix}
            x^{(0)}_2\\ y^{(0)})
        \end{pmatrix} \neq 0$ we have that there exist a constant $c>0$
        \begin{equation}
        \|z_{t}-z_{\star}\|^2
        \geq c \cdot\left( 1-\frac{2\mu^2}{1+\mu^2}\sigma_{\min}(D_k)\right)^{2t} \|z_0-z_{\star}\|^2
        =  c \cdot\left( 1-\frac{2\sigma_{\min}(D_k)}{\kappa_{out}}\right)^{2t} \|z_0-z_{\star}\|^2
    \end{equation}
    Thus by equivalence of norms (Remark~\ref{thm:remark}) we also have such a result for $\|\cdot\|_{\dagger_k}$.
    Observing that $( 1-\frac{2\mu^2}{1+\mu^2}\sigma_{\min}(D_k))^2 \geq 1-\frac{4\mu^2}{1+\mu^2}\sigma_{\min}(D_k)$ gives the result.

\end{proof}

{
\renewcommand{\thetheorem}{\ref{thm:conv-w}}
    \begin{corollary}
   Let $F$ be $L$-Lipschitz and $\mu$-strongly monotone with respect to the norm $\|\cdot\|_M$, where $M$ is symmetric positive definite with $\sigma_{\max}(M) \leq 1$. If $z_{t+1} = \Phi \theta_{t+1}$ where $\theta_{t+1}$ is taken as $k$ gradient steps on $\tilde{\ell}_t(\theta)$~\eqref{eq:surr-w} and $\eta = \nicefrac{\mu }{L^2 \sigma_{\max}(\tilde{D}^k)}$ then
\begin{align*}
    \|\tilde{z}_{t+1} -\tilde{z}_\star\|^2_{\tilde{\dag}_k} \leq  \|\tilde{z}_t-\tilde{z}_\star\|^2_{\tilde{\dag}_k}\left(1- \frac{1}{\kappa_{\mathrm{out}}} \cdot \frac{\sigma_{\min}(\tilde{D}^k)}{\sigma_{\max}(\tilde{D}^k)}\right),
\end{align*}
where $\tilde{z}_t = M^{1/2}z_t$, $\|z\|^2_{\tilde{\dag}_k} = \langle z, (\tilde{D}^k)^\dag z\rangle$ and $\nicefrac{\sigma_{\min}(\tilde{D}^k)}{\sigma_{\max}(\tilde{D}^k)} = \nicefrac{(1-(1- \tilde{\sigma}^2_{\min})^k)}{(1-(1- \tilde{\sigma}^2_{\max})^k)}$, where $\tilde{\sigma}_{\max}^2$ and $\tilde{\sigma}_{\min}^2$ are the maximum and minimum positive singular values of $\Phi^\top M \Phi$.
    \end{corollary}
}

\begin{proof}
Observe that $M^{1/2}$ as well as $M^{-1/2}$ exist, are unique, and symmetric because $M$ is symmetric and positive definite. We also have that $\|z\|_M^2 = \|M^{1/2}z\|^2$ so $k$ gradient steps on \eqref{eq:surr-w} is equivalent to $k$ gradient steps on
    \[
    \frac{1}{2}\|\tilde{\Phi}\theta - \tilde{\Phi}\theta_t+\eta\tilde{F}(z_t)\|^2.
    \]
    Therefore, by Prop.~\ref{thm:gd-surr}
    \[
    \tilde{z}_{t+1} = \tilde{z}_t -\eta \tilde{D}^k\tilde{F}(z_t).
    \]
    Since $\tilde{D}^k = \Id-(\Id-\tilde{\Phi}\tilde{\Phi}^\top)^k$ we have that the singular values of $\tilde{D}^k$ are of the form $1-(1-\tilde{\sigma}^2)^k)$ where $\tilde{\sigma}$ is a singular value of $\tilde{\Phi}$. It then follows that 
    \[
    \tilde{\sigma}^2_{\max} = \sigma_{\max}(\tilde{\Phi}^\top \tilde{\Phi})  = \sigma_{\max}(\Phi^\top M\Phi),
    \]
    and similarly for $\tilde{\sigma}^2_{\min}$.
    Additionally, by the submultiplicativity of $\sigma_{\max}$ and $\sigma_{\max}(M) \leq 1$ we have that 
    $\tilde{\sigma}^2_{\max} \leq \sigma_{\max}^2$. Therefore
    \[
    \sigma_{\max}(\tilde{D}^k) \leq 1-(1-\tilde{\sigma}^2_{\max})^k \leq 1-(1-\sigma^2_{\max})^k \leq 1. 
    \]
    It remains to show that $\tilde{F} = M^{1/2}F$ is $L$-smooth and $\mu$ strongly monotone  with the Euclidean norm with respect to any two points $\tilde{x} = M^{1/2}x$, $\tilde{y}=M^{1/2}y$. 
    Strong monotonicity follows directly by assumption 
    \begin{align*}
        \langle\tilde{F}(x)-\tilde{F}(y), \tilde{x}-\tilde{y}\rangle &= \langle F (x) - F(y),M(x-y)\rangle \\
        &\geq \mu\|x-y\|^2_M = \mu\|\tilde{x} -\tilde{y}\|^2.
    \end{align*}
    Similarly,
    \begin{align*}
        \|\tilde{F}(x) - \tilde{F}(y)\|^2 = \|F(x)-F(y)\|_M^2 \leq L^2\|x-y\|^2_M = \|\tilde{x}-\tilde{y}\|^2.
    \end{align*}
    The result then immediately follows by Thm.~\ref{thm:conv}.
    
\end{proof}

\section{Optimal $k^\star$}\label{app:k^*}
\begin{proposition}
\label{thm:compute-opt-F}
Given the definition of $k^\star$ from \ref{def:compute-optimal} we have that
the minimizer $F$~\eqref{eq:cost} satisfies
\begin{equation*}
    \hat{k} = \arg \min_{k} F(k) = \arg \min_k \rho(k)^{\frac{1}{c+k}}.
\end{equation*}
Furthermore, if $\rho_{\ell}(k)$ is a lower bound on the worst-case contraction factor then for all $k$ it holds
\begin{equation*}
    \rho_{\ell}(k)^{\frac{1}{c+k}} \leq \sup_{\mathcal{F}(\kappa_{\mathrm{out}},\kappa_{\mathrm{in}})}\underset{t\to \infty}{\lim \inf} \left(\frac{\|z_{t}-z_{\star}\|^2}{\|z_0-z_\star\|^2}\right)^{\frac{1}{t(c+k)}} \leq \rho(k)^{\frac{1}{c+k}}.
\end{equation*}
\end{proposition}
\begin{proof}
    By Remark~\ref{thm:remark} we have that $\|\cdot\|_{\dag_k}$ and $\|\cdot\|$ are equivalent over $\mathcal{R}(\Phi)$ up to a constant that depends on $k$. Then by Thm.~\ref{thm:conv} and if $\rho_\ell(k)$ is a worst-case contraction factor it holds that there exists an instance in $\mathcal{F}(\kappa_{\mathrm{out}},\kappa_{\mathrm{in}})$ such that
    \begin{align*}
        d'(k)\rho_\ell(k)^t\leq d'(k)\frac{\|z_{t}-z_{\star}\|_{\dag_k}^2}{\|z_0-z_\star\|_{\dag_k}^2}\leq\frac{\|z_{t}-z_{\star}\|^2}{\|z_0-z_\star\|^2}\leq d(k)\frac{\|z_{t}-z_{\star}\|_{\dag_k}^2}{\|z_0-z_\star\|_{\dag_k}^2} \leq d(k)\rho(k)^t.
    \end{align*}
    The first inequality follows by definition of the worst-case contraction factor and the last inequality by Thm.~\ref{thm:conv}. Finally the remaining inequalities follow from Remark~\ref{thm:remark}.
    The result then follows by considering the limit 
    \begin{align*}
        \lim_{t\to \infty}(d\rho^t)^{\frac{1}{t(c+k)}}=\rho^{\frac{1}{c+k}}.
    \end{align*}
    The equivalence of minimizers then follows by the following transformations
    \begin{align*}
        \arg \min \rho(k)^{\frac{1}{c+k}} &\Leftrightarrow \arg \min \frac{\ln(\rho(k))}{c+k} \\
        &\Leftrightarrow \arg \max \frac{c+k}{\ln(\rho(k))}\\
        &\Leftrightarrow \arg \min -\frac{c+k}{\ln(\rho(k))} = F(k).
    \end{align*}
\end{proof}

The cost function to minimize is 
\begin{align}\label{eq:cost}
    F(k) = \frac{c+k}{-\ln(1- \nicefrac{1}{\kappa_{\mathrm{out}}}(1-(1-\sigma^2_{\min})^k)}.
\end{align}

For convenience we introduce the following substitutions:

\begin{itemize}
    \item $x=(1-\sigma_{\min}^2)$
    \item  $a = -\ln(x)$
    \item $u(k) = \nicefrac{1}{\kappa_{\mathrm{out}}}(1-x^k)$
    \item $u'(k) = -\nicefrac{1}{\kappa_{\mathrm{out}}} \ln (x) x^k$.
\end{itemize}

The following approximation will also be useful.

\begin{lemma}\label{thm:ln-ineq}
For $x \in (0,\nicefrac{1}{\kappa_{\mathrm{out}}})$ and $\kappa_{\mathrm{out}}>1$ the following holds
    \begin{equation}
    \frac{x}{1-x} \gamma(\kappa_{\mathrm{out}})  <-\ln(1- x) < \frac{x}{1-x}.
\end{equation}
where $\gamma(\kappa_{\mathrm{out}}) = (1-\kappa_{\mathrm{out}})\ln(1-\nicefrac{1}{\kappa_{\mathrm{out}}}) \quad \kappa_{out}>1$.
\end{lemma}
\begin{proof}
    The upper and lower bounds follow from the strict concavity of the function $f(x) = -\ln(1-x) (1-x)$.
    The upper bound comes from the fact that the tangent at $0$ upper bounds the function, 
    \[
        f(x) < f(0)+f'(0)x = x.
    \]
    The lower bound comes from
    the fact that for all $t \in (0,1)$
    \[
       f(tr) = f(tr + (1-t)0) > tf(r) +(1-t)f(0) = tf(r).
    \]
    Taking $t= x\cdot\kappa_{\mathrm{out}}$ gives the desired inequality.
\end{proof}

\begin{definition}\label{def:quasi-convex}
A function $f$ is strictly quasi-convex if 
\[
f(\alpha x + (1-\alpha)y)< \max\{f(x), f(y)\}.
\]
\end{definition}

\begin{lemma}\label{thm:unique_k_opt}
    F is coercive over the interval $(0,+\infty)$ and strictly quasi-convex with a unique minimizer $k^\star$. Furthermore, $k^\star$ is the solution to the implicit equation
\begin{equation} \label{eq:stationarity}
        -\ln(1-u(k^\star)) = (c+k^{\star})\frac{u'(k^\star)}{1-u(k^\star)}.
    \end{equation}
\end{lemma}
\begin{proof}
    We denote the inverse of the outer loop condition number as $r= \nicefrac{1}{\kappa_{\mathrm{out}}}$. Observe that $\lim_{k\to 0^{+}}F(k) = \frac{c}{0^{+}} = +\infty$. Similarly, 
    $\lim_{k\to \infty} F(k) = \frac{+\infty}{-\ln(1-r)} = +\infty$.
    Therefore $F$ is coercive and has a minimizer $k^\star$.

    Next we show that denominator of  $F(k)$, $D(k)$, is strictly concave implying that $F$ is strictly quasi-convex.
    \begin{align}
        D'(k) &= \frac{d}{dk}-\ln(1-u(k)) = \frac{u'(k)}{1-u(k)} \nonumber\\
        D''(k) &= \frac{u''(k)(1-u(k)) + u'(k)^2}{(1-u(k))^2} \nonumber\\
        &= \frac{\ln(x)u'(k)(1-u(k)) + u'(k)^2}{(1-u(k))^2} \nonumber\\
        &= \frac{\ln(x)u'(k)(1-u(k)) -  \ln(x)u'(x)r x^k}{(1-u(k))^2} \nonumber\\
        &= \frac{\ln(x)u'(k)\left((1-u(k)) -r x^k\right)}{(1-u(k))^2} \nonumber\\
        &= \frac{\ln(x)u'(k)(1-r)}{(1-u(k))^2} < 0.\label{eq:D-inequality}
    \end{align}
    Where the inequality follows from $u'(k) > 0$ and $\ln(x) < 0$ since $0 < x < 1$. 

    To show strict quasi-convexity consider two points $x, y$, and without loss of generality let $f(y) = \max\{f(x), f(y)\}$. Then strict convexity requires that for all $z = \alpha x + (1-\alpha)y$ where $\alpha \in (0,1)$ we have $f(z) < f(y)$ or equivalently $c+z < D(z)f(y)$. Since $D >0$ and it is strictly concave we have 
    \begin{align*}
        c+z &= \alpha(c+x) +(1-\alpha)(c+y)\\
            &= \alpha D(x)f(x) + (1-\alpha)D(y)f(y) \\
            &\leq \alpha D(x)f(y) + (1-\alpha)D(y)f(y) \\
            &= f(y)\left(\alpha D(x) + (1-\alpha)D(y) \right)\\
            & < f(y) D(z).
    \end{align*}
    Where the first inequality follows from $f(y) \geq f(x)$ and $D > 0$. The last inequality follows from strict concavity of $D$. 

    By the first-order optimality condition we have that $k^\star$ must satisfy
    \[
        0=F'(k^\star) \propto  D(k^\star)-(c+k^\star)D'(k^\star).   
    \]
    Which is exactly the condition \eqref{eq:stationarity}.
\end{proof}

\begin{proposition}\label{thm:c_zero}
    If $c =0$ then $F(k)$ is monotonically increasing in $k$.
\end{proposition}

\begin{proof}
    It suffices to show that $\frac{F(k)}{dk} > 0$ when $c =0$.
    We have that when $c=0$
    \begin{align*}
        \frac{F(k)}{dk} = \frac{-\ln(1-u(k)) -k\frac{u'(k)}{1-u(k)}}{-\ln(1-u(k))^2}.
    \end{align*}
    Therefore we need to show that 
    \begin{align}
                -\ln(1-u(k)) - \frac{u'(k)}{1-u(k)} &= D(k) -kD'(k) > 0.
    \end{align}
Where $D(k) = -\ln(1-u(k))$. From Lemma \ref{thm:optk} we showed that $D$ is strictly concave, therefore it follows that
\begin{align*}
    0 = D(0) < D(k) + D'(k)(0-k)  =  D(k) -k D'(k),
\end{align*}
which proves the desired condition.
\end{proof}


\begin{proposition}
   Let $k^\star$ minimize $F(k)$ (\ref{eq:computecost}), then  $k_l \leq k^\star$ where

\[
k_l=
\frac{-W_{-1}\!\left(-\tfrac{(1-\sigma^2_{min})^c}{e}\right)-1}{-\ln (1-\sigma^2_{min})}-c
\]

and $W_{-1}$ is the secondary branch of Lambert W function.
\end{proposition}
    
\begin{proof}
    
    

    By (\ref{eq:stationarity}), $k^\star$ must satisfy,

    \begin{equation}
        c+k^\star = \frac{-\ln(1-u(k^\star)) \cdot (1-u(k^\star))}{u'(k^\star)}
    \end{equation}
    



    Using Lemma \ref{thm:ln-ineq}, we get 
    \begin{equation} \label{eq:boundaryineq}
        (c+k^\star) < \frac{u(k^\star)}{u'(k^\star)}.
    \end{equation} 

Let $a = -\ln x$ and let $k_l$ satisfy \eqref{eq:boundaryineq} with equality, then
 \begin{align}
     (c+k_l) &= \frac{u(k_l)}{u'(k_l)}\\
     &=  \frac{1-x^{k_l}}{a x^{k_l}}\\ 
    &= \frac{x^{-k_l} - 1}{a}.
 \end{align}

 Rearranging and writing $x^{-k_l} = e^{ak_l}$
\begin{align}
    a(c+k_l) + 1 &= e^{a k_l}\\
    (ac + ak_l + 1) e^{-ak_l} &= 1\\
    -(ac + ak_l + 1) e^{-(ac+ak+1)} &= -e^{-(ac+1)}.
\end{align}



This is of the form $ye^y=X$ with $X> -\frac{1}{e}$. Since we assume $a,c,k_l>0$, we require $y<-1$. Therefore, $y=W_{-1}(X)$ where $W_{-1}$ is the secondary branch of the Lambert W function. 

Isolating for $k_l$, we have the closed form,
\begin{equation}\label{eq:kstarlambert}
    k_l = \frac{-W_{-1}\left(-e^{-(ac+1)}\right) - 1}{a} - c
\end{equation}

From inequality (\ref{eq:boundaryineq}), let the function $h(k)$ be the difference between the RHS and the LHS,

\begin{align}
    h(k) &= \frac{u(k)}{u'(k)} - (c+k) \\
     &= \frac{e^{ak}-1}{a}- (c+k).
\end{align}
Taking the derivative with respect to $k$, we have
\begin{align*}
    h'(k)&=  e^{ak}-1 >0.
\end{align*}

Hence, $h(k)$ is strictly increasing for all $k>0$. Since $k_l$ is a root of the boundary condition, $h(k^{\star})>h(k_l)$ is true if and only if $k^\star>k_l$.
\end{proof}
\begin{proposition} \label{thm:k_upper}
   Let $k^\star$ minimize $F(k)$ (\ref{eq:computecost}), then  $k'' \geq k^\star$ where
\[
k'' = \frac{-W_{-1}\!\left(-\gamma\, e^{-\gamma}\, (1-\sigma_{\min}^2)^c\right) - \gamma}{a} - c,
\]
where $\gamma(\kappa_{\mathrm{out}})=(1-\kappa_{\mathrm{out}})\ln(1-r), {\kappa_{\mathrm{out}}} > 1$
and $W_{-1}$ is the secondary branch of Lambert W function.
\end{proposition}

\begin{proof}
    By (\ref{eq:stationarity}), $k^\star$ must satisfy,
    \begin{equation}
        c+k^\star = \frac{-\ln(1-u(k^\star)) \cdot (1-u(k^\star))}{u'(k^\star)}.
    \end{equation}
    Using Lemma \ref{thm:ln-ineq}, which states that $-\ln(1-u)(1-u) \geq u \cdot \gamma$ for all $u \in (0, r]$, where $\gamma(\kappa_{\mathrm{out}})=(1-\kappa_{\mathrm{out}})\ln(1-r)$, we get
    \begin{equation} \label{eq:boundaryineq-tight}
        (c+k^\star) \geq \gamma \cdot \frac{u(k^\star)}{u'(k^\star)}.
    \end{equation}
    Let $a = -\ln x$ and let $k''$ satisfy \eqref{eq:boundaryineq-tight} with equality, then
    \begin{align}
        (c+k'') &= \gamma \cdot \frac{u(k'')}{u'(k'')} \\
        &= \gamma \cdot \frac{\kappa_{\mathrm{out}}(1-x^{k''})}{\kappa_{\mathrm{out}} a x^{k''}} \\
        &= \gamma \cdot \frac{x^{-k''} - 1}{a}.
    \end{align}
    Rearranging and writing $x^{-k''} = e^{ak''}$,
    \begin{align}
        \frac{a(c+k'')}{\gamma} + 1 &= e^{ak''} \\
        (ac + ak'' + \gamma)\, e^{-ak''} &= \gamma \\
        -(ac + ak'' + \gamma)\, e^{-(ac+ak''+\gamma)} &= -\gamma\, e^{-\gamma}\, e^{-ac}.
    \end{align}
    This is of the form $y e^y = X$. The boundary equation $\gamma(e^{ak}-1)/a = c+k$ admits a unique positive root: $f(k) = \gamma(e^{ak}-1)/a$ is convex with $f(0) = 0$ and $f'(0) = \gamma < 1$, while $g(k) = c+k$ is linear with $g(0) = c > 0$, so the two curves cross exactly once for $k > 0$. At this root, $y = -(ac + ak'' + \gamma) < -1$ (with equality only in the degenerate limit $X = -1/e$). Therefore $y = W_{-1}(X)$ where $W_{-1}$ is the secondary branch of the Lambert W function. Isolating for $k''$, we have the closed form,
    \begin{equation} \label{eq:kstarlambert-tight}
        k'' = \frac{-W_{-1}\!\left(-\gamma\, e^{-\gamma}\, e^{-ac}\right) - \gamma}{a} - c.
    \end{equation}
    From inequality \eqref{eq:boundaryineq-tight}, let the function $h(k)$ be the difference between the RHS and the LHS,
    \begin{align}
        h(k) &= \gamma \cdot \frac{u(k)}{u'(k)} - (c+k) \\
        &= \gamma \cdot \frac{e^{ak}-1}{a} - (c+k).
    \end{align}
    Taking the derivative with respect to $k$,
    \begin{align*}
        h'(k) = \gamma\, e^{ak} - 1,
    \end{align*}
    which is positive for $k > -\ln\gamma/a$. Hence $h(k)$ is strictly increasing past this point, and $k''$ is the unique positive root. Therefore $h(k^\star) \leq h(k'')$ is true if and only if $k^\star \leq k''$.
\end{proof}

\begin{proposition}\label{thm:gain-c}
     Considering the limit $c \to \infty$
     we have the that 
     \[
      k^\star \sim \frac{\ln(c)}{-\ln(1-\sigma_{\min}^2)}.
     \]
     Moreover, the compute gain with respect to a single-step inner-loop $G(k^\star) := F(1)/F(k^\star)$ can be asymptotically lower bounded:
    \begin{equation}
        G(k^\star) \gtrsim \frac{\ln(1-r)}{\ln(1-r \sigma_{\min}^2)}
    \end{equation}
     where $f\gtrsim g$ means that there exists $h$ such that $g \geq h$ and $h \sim g$.
\end{proposition}
\begin{proof}
We use the fact that 
\begin{equation}
    G(k^\star) := F(1)/F(k^\star) \geq  F(1)/F(k)
\end{equation}
for any $k$ and that 
\begin{equation}
 F(k) = \frac{c+k}{-\ln(1- \nicefrac{1}{\kappa_{\mathrm{out}}}(1-(1-\sigma^2_{\min})^k)}\,.
\end{equation}
When $c\to +\infty$ we have $ (1-\sigma_{\min}^2)^c \to 0$. Therefore, using the asymptotic equivalence $W_{-1}(x) \sim \ln(-x) -\ln(-\ln(-x)$ we have that for any constant $y >0$
\begin{align*}
    W_{-1}&(-ye^{-y}(1-\sigma_{\min}^2)^c) -y\\
    \sim &\ln(y) + c\ln(1-\sigma_{\min}^2) -\ln(-\ln(y)+y -c\ln(1-\sigma_{\min}^2))\\
    \sim& \ln(y) + c\ln(1-\sigma_{\min}^2) \\
    &-\ln\left(-c\ln(1-\sigma_{\min}^2)\left(1+\frac{-\ln(y)+y}{-c\ln(1-\sigma_{\min}^2)}\right) \right)\\
    \sim& \ln(y) + c\ln(1-\sigma_{\min}^2) -\ln(c) -\ln(-\ln(1-\sigma_{\min}^2)) \\
    \sim & c\ln(1-\sigma_{\min}^2) -\ln(c).
\end{align*}
Using this equivalence in the upper and lower bound of $k^\star$ in Prop.~\ref{thm:optk} gives
\begin{align*}
    k^\star \sim \frac{\ln(c)}{-\ln(1-\sigma_{\min}^2)}.
\end{align*}

Thus we consider $k=\frac{\ln(c)}{-\ln(1-\sigma_{\min}^2)}$, rearranging we also have that $(1-\sigma_{\min}^2)^{k} = \frac{1}{c}$. Therefore,
\begin{equation}
    F(k) =\frac{c + k}{-\ln(1-\nicefrac{1}{\kappa_{\mathrm{out}}}(1-(1-\sigma_{\min}^2)^k))} = \frac{c-\nicefrac{\log(c)}{\ln(1-\sigma_{\min}^2)}}{-\ln(1-\nicefrac{1}{\kappa_{\mathrm{out}}}(1-\frac{1}{c}))}.
\end{equation}
Hence, 
\begin{align*}
    G(k^\star) \geq \frac{F(1)}{F(k)} &= \frac{c+1}{c-\nicefrac{\log(c)}{\ln(1-\sigma_{\min}^2)}} \cdot \frac{-\ln(1-r(1-\frac{1}{c}))}{-\ln(1-r\sigma_{\min}^2)} \\
    &\sim \frac{\ln(1-r)}{\ln(1-r \sigma_{\min}^2)}.
\end{align*}
\end{proof}

\begin{proposition}\label{thm:lim-sigma}
     Considering the limit $\sigma_{\min}^2 \to 0$
     we have the that 
     \[
       \sqrt{\frac{2 c}{\sigma^2_{\min}}} \lesssim k^\star \lesssim -\frac{W_{-1}(-\gamma e^{-\gamma})+\gamma}{\sigma_{\min}^2}
     \]
     Moreover, the compute gain with respect to a single-step inner-loop $G(k^\star) := F(1)/F(k^\star)$ can be asymptotically lower bounded:
    \begin{equation}
        G(k^\star) \gtrsim c+1
    \end{equation}
     where $f\gtrsim g$ means that there exists $h$ such that $g \geq h$ and $h \sim g$.
\end{proposition}

\begin{proof}
We use the fact that 
\begin{equation}
    G(k^\star) := F(1)/F(k^\star) \geq  F(1)/F(k)
\end{equation}
for any $k$ and that 
\begin{equation}
 F(k) = \frac{c+k}{-\ln(1- \nicefrac{1}{\kappa_{\mathrm{out}}}(1-(1-\sigma^2_{\min})^k)}\,.
\end{equation}

From Prop.~\ref{thm:optk}, we have
\begin{align*}
    k_{\ell} \leq k^{\star} \leq k''.
\end{align*}
We first proceed by the lower bound $k_{\ell}$

When $\sigma_{\min}^2 \to 0$ we have $ (1-\sigma_{\min}^2)^c \to 1$. 
Therefore, since $W_{-1}(x) = -1 -\sqrt{2(ex+1)}+ O(ex+1)$ when $x \to -\nicefrac{1}{e}^+$ we have
\begin{align*}
    k_\ell &= \frac{\sqrt{2(1-(1-\sigma_{\min}^2))^c}+O((1-(1-\sigma_{\min}^2))^c)}{-\ln(1-\sigma_{\min}^2)}-c\\
    &\sim\frac{\sqrt{2(1-(1-\sigma_{\min}^2)^c)}}{-\ln(1-\sigma_{\min}^2)} \\
    &\sim \frac{\sqrt{2c\sigma_{\min}^2}}{-\ln(1-\sigma_{\min}^2)}\\
    &\sim \sqrt{\frac{2c}{\sigma_{\min}^2}}.
\end{align*}
Where the last two equivalences follow from 
$(1-\sigma_{\min}^2)^c \sim 1-c\sigma_{\min}^2$, and
$-\ln(1-\sigma_{\min}^2) \sim \sigma_{\min}^2$.


For the upper bound consider
\begin{align*}
    k'' &= \frac{-W_{-1}\!\left(-\gamma\, e^{-\gamma}\, (1-\sigma_{\min}^2)^c\right) - \gamma}{-\ln(1-\sigma_{\min}^2)} - c.
\end{align*}
Therefore we have
\begin{align*}
    k'' &\sim -\frac{W_{-1}(-\gamma e^{-\gamma})+\gamma}{-\ln(1-\sigma_{min}^2)} \\
    &\sim -\frac{W_{-1}(-\gamma e^{-\gamma})+\gamma}{\sigma_{min}^2}. 
\end{align*}

For the compute gain we can consider $F(k_\ell)$ and consider the limit 
$\lim_{\sigma_{\min}\to 0} F(1)/F(k_\ell)$.
By Prop.~\ref{thm:gain-sigma} this limit is at least $c+1$ which gives the desired result, $G(k^\star) \gtrsim c+1$.
\end{proof}

\begin{proposition}\label{thm:lim-rho-1}
    When $\kappa_{\mathrm{out}} \to 1$,
     \[ k^{\star}\gtrsim
     \frac{(1-x^{k_l})^2}{-2\kappa_{\mathrm{out}}\ln(1-\sigma_{\min}^2)} \cdot \ln\ln\frac{1}{1-r}\,.
     \]
     Moreover, in the limit $\kappa_{\mathrm{out}}\to1$ the compute gain with respect to a single-step inner-loop $G(k^\star) := F(1)/F(k^\star)$ can be asymptotically lower bounded:
    \begin{equation}
        G(k^\star) \gtrsim c+1
    \end{equation}
     where $f\gtrsim g$ means that there exists $h$ such that $g \geq h$ and $h \sim g$.
\end{proposition}

\begin{proof} the first fact is proven is Prop.\ref{prop:rho-bound}. For the second part of the proposition, we use the fact that 
\begin{equation}
    G(k^\star) := F(1)/F(k^\star) \geq  F(1)/F(k)
\end{equation}
for any $k$ and that 
\begin{equation}
 F(k) = \frac{c+k}{-\ln(1- \nicefrac{1}{\kappa_{\mathrm{out}}}(1-(1-\sigma^2_{\min})^k)}\,.
\end{equation}

We will use that (Prop.\ref{prop:rho-bound})
\[
    k^{\star}\gtrsim
     \frac{(1-x^{k_l})^2}{-2\kappa_{\mathrm{out}}\ln(1-\sigma_{\min}^2)} \cdot \ln\ln\frac{1}{1-r}\,.
     \]

To estimate the compute gain we then consider 
\begin{align*}
        F&\left(\frac{-\ln(1-r)}{-\ln(1-\sigma_{\min}^2)}\right) = \\
        &\frac{c+\nicefrac{\ln(1-r)}{\ln(1-\sigma_{\min}^2)}}{-\ln(1-r(1-(1-\sigma_{\min}^2)^{\nicefrac{\ln(1-r)}{\ln(1-\sigma_{\min}^2)}})}.
\end{align*}
Making the substitution $y = -\ln(1-r)$ we have
\begin{align}
\frac{c -\nicefrac{y}{\ln(1-\sigma_{\min}^2)}}{-\ln(1-(1-e^{-y})(1-e^{-y}))}&=\frac{c -\nicefrac{y}{\ln(1-\sigma_{\min}^2)}}{-\ln(1-(1-e^{-y})(1-e^{-y}))}\\
    &= \frac{c -\nicefrac{y}{\ln(1-\sigma_{\min}^2)}}{-\ln(2e^{-y} - e^{-2y})} \\
    &= \frac{c -\nicefrac{y}{\ln(1-\sigma_{\min}^2)}}{-\ln(e^{-y}(2 - e^{-y}))}\\
    &= \frac{c -\nicefrac{y}{\ln(1-\sigma_{\min}^2)}}{y-\ln(2-e^{-y})}.
\end{align}
Taking the limit $\kappa_{\mathrm{out}} \to 1$ and $y\to+\infty$ gives 
\begin{equation}
    F\left(\frac{-\ln(1-r)}{-\ln(1-\sigma_{\min}^2)}\right)\to \frac{1}{-\ln(1-\sigma_{\min}^2)}.
\end{equation}
Since  
\begin{equation}
    F(1) =\frac{c+1}{-\ln(1-\sigma_{\min}^2)}
\end{equation}
we get the result.
\end{proof}

\begin{proposition}\label{thm:lim-rho-0}
    The following limit holds
     \[
      \lim_{\kappa_{\mathrm{out}} \to \infty} k^\star = k_{\ell} 
     \]
     Moreover, in the limit $\kappa_{\mathrm{out}}\to \infty$ the compute gain with respect to a single-step inner-loop $G(k^\star) := F(1)/F(k^\star)$ can be asymptotically lower bounded:
    \begin{equation}
        G(k^\star) \gtrsim \frac{c+1}{-W_{-1}(-e^{-1}(1-\sigma_{\min}^2)^c)}
    \end{equation}
     where $f\gtrsim g$ means that there exists $h$ such that $g \geq h$ and $h \sim g$.
\end{proposition}
\begin{proof}

By Prop.~\ref{thm:rho_k_star} we have that $k^\star \to k_\ell$ as $\kappa_{\mathrm{out}} \to \infty$.
Now considering $F(k_\ell)$ we have
\begin{align*}
    F(k_\ell) &= \frac{c+k_\ell}{-\ln(1-u(k_\ell))} \\
    &\overset{\eqref{eq:boundaryineq}}{=} \frac{u(k_\ell)}{u'(k_\ell)} \cdot \frac{1}{-\ln(1-u(k_\ell))} \\
    & < \frac{1}{u'(k_\ell)} = \frac{\kappa_{\mathrm{out}}}{-\ln(x) x^{k_\ell}}.
\end{align*}
Where the last inequality follows from $u < -\ln(1-u)$ for $u\in (0,1)$.
Therefore we have that 
\begin{equation*}
    \begin{aligned}
    &G(k^\star) \geq \frac{F(1)}{F(k^\star)} > \\
    &\frac{c+1}{\kappa_{\mathrm{out}}\cdot\ln(1-r \sigma_{\min}^2)} \cdot \ln(1-\sigma_{\min}^2)(1-\sigma_{\min}^2)^{k_\ell}.
\end{aligned}
\end{equation*}

Taking the limit $\kappa_{\mathrm{out}} \to \infty$ gives $G(k^\star) \gtrsim \frac{-(c+1) \ln(1-\sigma_{\min}^2)(1-\sigma_{\min}^2)^{k_\ell}}{\sigma_{\min}^2}$. According to the stationary condition of $k_\ell$ \eqref{eq:stationarity}, we can make further simplifications,
\begin{align*}
    (1-\sigma_{\min}^2)^{k_\ell} &= x^{k_{\ell}} \\
    &= \frac{1}{-\ln(x)(c+k_{\ell})+1} \\
    &= \frac{1}{a(c+k_\ell)+1} \\
    &\overset{\eqref{eq:kstarlambert}}{=}\frac{1}{-W_{-1}(-e^{-1}(1-\sigma_{\min}^2)^c)}
\end{align*}
Altogether we have,
\begin{align*}
    G(k^\star) &\gtrsim \frac{-(c+1) \ln(1-\sigma_{\min}^2)(1-\sigma_{\min}^2)^{k_\ell}}{\sigma_{\min}^2}\\
    &= \frac{-(c+1) \ln(1-\sigma_{\min}^2)}{\sigma_{\min}^2} \cdot \frac{1}{-W_{-1}(-e^{-1}(1-\sigma_{\min}^2)^c)}\\
    &> \frac{c+1}{-W_{-1}(-e^{-1}(1-\sigma_{\min}^2)^c)}.
\end{align*}
Where the last inequality again uses $u < -\ln(1-u)$ for $u \in (0,1)$.
\end{proof}
\subsection{Limiting behaviours}

\begin{proposition}\label{thm:k-rho-derivative}
$k^\star$ as a function 
$\kappa_{\mathrm{out}}$ is monotonically decreasing
\[
\frac{dk^\star}{dr} > 0.
\]
\end{proposition}
\begin{proof}
From the optimality condition \eqref{eq:stationarity} we have that
\begin{equation}
    0 = f(k^\star, r) = (c+k^\star) \frac{u'(k^\star)}{1-u(k^\star)}+\ln(1-u(k^\star)).
\end{equation}
By the implicit function theorem we have that $k^\star = \psi(r)$ where
\[
\frac{d\psi}{dr} = -\frac{\frac{df(\psi(r), r)}{dr}}{\frac{df(\psi(r), r)}{dk}}.
\]
First we show that $\frac{df}{dk} < 0$.
\begin{align*}
    \frac{df}{dk} &= \frac{u'(k)}{1-u(k)} + (c+k)\frac{d}{dk}\left(\frac{u'(k)}{1-u(k)}\right) -\frac{u'(k)}{1-u(k)}\\
    &= (c+k)D''(k) < 0.
\end{align*}
Where $D''(k)$ and the inequality follows from \eqref{eq:D-inequality}.

By definition of $u$ and $u'$ we have that 
\[
\frac{du}{dr} = (1-x^k), \quad \frac{d u'} {dr} = -\ln(x)x^k.
\]
Therefore,
\begin{equation*}
    \begin{aligned}
    \frac{df}{dr} &= \frac{c+k}{(1-u(k))^2}\underbrace{\left[-\ln(x)x^k(1-u(k)) +u'(k)(1-x^k)\right]}_{(*)} \\
    &-\frac{(1-x^k)}{1-u(k)}.
\end{aligned}
\end{equation*}

Examining $(*)$ we have
\begin{align*}
    (*) &= -\ln(x)x^k(1-u(k)) -r \ln(x)x^k(1-x^k) \\
    &=-\ln(x)x^k(1-u(k)) -\ln(x)x^ku(k)\\
    &= -\ln(x)x^k.
\end{align*}
Plugging this expression back into $\frac{df}{dr}$ and combining both terms with a common denominator gives
\[
\frac{df}{dr} = \frac{-(c+k)\ln(x)x^k - (1-x^k)(1-u(k))}{(1-u(k))^2}.
\]
It remains to show that the numerator is positive. By the optimality condition \eqref{eq:stationarity} we have that
\begin{align*}
    -(c+k)\ln(x)x^k &= \frac{\ln(1-u(k))(1-u(k))}{u'(k)}\ln(x)x^k\\
    &=-\frac{\ln(1-u(k))(1-u(k))}{r} >\frac{ u(k)(1-u(k))}{r}\\
    &=(1-x^k)(1-u(k)).
\end{align*}
Where the inequality follows from $-\ln(1-u) > u$ for all $0< u <1$. Therefore we have that numerator is strictly positive and hence $\frac{df}{dr} > 0$ which proves that $\frac{d\psi}{dr} > 0$.
\end{proof}

\begin{proposition}\label{thm:rho_k_star}
The optimal $k^\star$ as a function of $r$ has the following limits:
\begin{itemize}
    \item $\lim_{r \to 1}k^\star = +\infty$
    \item $\lim_{r \to 0}k^\star = k_l$.
\end{itemize}

\end{proposition}
\begin{proof}



By taking the limit $r\to 0$ from the upper bound in Prop.~\ref{thm:optk}, we have that 
$\lim_{\kappa_{\mathrm{out}}\to\infty}\gamma(\kappa_{\mathrm{out}})=1$ and so the upperbound on $k^\star$ approaches the lower bound $k_l$.

To consider the other direction, take monotonically increasing sequence $r_n \to 1$. 
Suppose $k_n \to L$ to some finite $L$. Since $r_n \to 1$ we have by the stationary condition \eqref{eq:stationarity}
\begin{align}
    c+ L  &= \lim_n c+k_n = \lim_n -\frac{\ln(1-u(k_n))(1-u(k_n))}{u'(k_n)}\\
    &= \lim_n\frac{-\ln(x^L)x^L}{-\ln(x)x^L} = L.
\end{align}
Which is a contradiction since $C >0$. Therefore $k_n \to +\infty$.

\end{proof}

\begin{proposition}\label{thm:sigma_c_k_star}
The following limits hold:
\begin{itemize}
    \item $\lim_{\sigma_{\min}\to 0}k^\star = +\infty$
    \item $\lim_{c \to \infty} k^\star = +\infty$
\end{itemize}

\end{proposition}
\begin{proof}

    Recall that $W_{-1}(x)$ is such that 
    \begin{equation}\label{eq:lambert-w}
        W_{-1}(x)e^{W_{-1}(x)} = x. 
    \end{equation}
    
    It suffices to look at the lower bound $k'$. For simplicity let $a = -\ln(1-\sigma_{\min}^2)$, then we have that
    \[
    k' = -\frac{W_{-1}(-e^{-(ca+1)})-1}{a} -c.
    \]
    
    Taking the limit $\sigma_{\min} \to 0 \Rightarrow a \to 0$ gives the following indetermintate form
    \[
    \frac{-W_1(-e^{-1}) - 1}{a} = \frac{0}{0},
    \]
    using the fact that $W_{-1}(-e^{-1}) = -1$. 
    Recalling that $W'_{-1}(x) = \frac{1}{x + e^{W(x)}}$, and denoting $w_{-1} = W_{-1}(-e^{-(ca+1)})$, by L'Hopital's rule we have
    \begin{align*}
        \lim_{a \to 0}k' &= \lim_{a \to 0}\frac{-ce^{-(ca+1)}}{-e^{-(ca+1)}+e^{w_{-1}(-e^{-(ca+1)})}} -c \\
        &= \lim_{a \to 0} \frac{w_{-1}}{w_{-1}}\cdot\frac{-ce^{-(ca+1)}}{-e^{-(ca+1)}+e^{w_{-1}}}-c\\
        &= \lim_{a \to 0}\frac{cw_{-1}}{w_{-1}+1}-c \\
        &= \lim_{a \to 0}\frac{c}{1 + \nicefrac{1}{w_{-1}}} -c 
         =+\infty.
    \end{align*}
    The third equality follows from \eqref{eq:lambert-w} and 
    the last line follows from $w_1 \to -1$ from the left.
    
    Since on the secondary branch $W_{-1}$ is negative we have the following relationship  by negating both sides and taking the log in \eqref{eq:lambert-w}
    \[
    \ln(-W_{-1}(x)) +W_{-1}(x) = \ln(-x).
    \]
    Applying this to $x=-e^{-(ca+1)}$ we have
    \[
    \ln (-W_{-1}(-e^{-(ca+1)})) +W_{-1}(-e^{-(ca+1)}) = -(ca+1).
    \]
    Plugging this back into $k'$ we have 
    \begin{align}
            k' = \frac{\ln(-W_{-1}(-e^{-(ca+1)}))}{a}. \label{eq:k_lower_ln}
    \end{align}
    Taking the limit $c \to \infty$ we have
    \[
    k' \to \frac{\ln(-W_{-1}(0^-))}{a} = \frac{\ln(+\infty)}{a} = +\infty.
    \]

\end{proof}

\begin{proposition}\label{prop:rho-bound}
    when $r \to 1$, we have that
    \[ k^{\star} \gtrsim \frac{(1-x^{k_l})^2}{-2\ln(1-\sigma_{\min}^2)} \cdot \ln\ln\frac{1}{1-r}
    \]
\end{proposition}
\begin{proof}
    Considering all variables constant except for $r$ we have that $k^\star$ depends on $r$ and we write $k^\star(r)$.
    From Prop.~\ref{thm:k-rho-derivative} we have that
    \begin{align}
        &\frac{dk^\star(r)}{d r} \\
        &= -\frac{(1-u(k^\star))^2}{(c+k^\star) \ln(x)u'(k^\star)(1-r)} \cdot \\
        &- \frac{(c+k^\star)\ln(x)x^{k^\star}+(1-x^{k^\star})(1-u(k^\star))}{(1-u(k^\star))^2}\\
        &=\frac{(c+k^\star)\ln(x)x^{k^\star}+(1-x^{k^\star})(1-u(k^\star))}{(c+k^\star) \ln(x)u'(k^\star)(1-r)}\\
        &=\frac{(c+k^\star)\ln(x)x^{k^\star}+(1-x^{k^\star})(1-u(k^\star))}{-(c+k^\star) \ln^2(x)r x^{k^\star}(1-r)} \\
        &= \frac{-1}{\ln(x)r (1-r)}
        - \underbrace{\frac{(1-x^{k^\star})(1-u(k^\star))}{(c+k^\star) \ln^2(x)r x^{k^\star}(1-r)}}_{(\ast)}.
    \end{align}
    Examining $(\ast)$ and using the stationary point condition of $k^
    \star$ we have 
    \begin{align*}
        (\ast) &= \frac{(1-x^{k^\star})u'(k^\star)}{ \ln^2(x)r x^{k^\star}(1-r)\ln(1-u(k^\star))}\\
        &= -\frac{(1-x^{k^\star})}{ \ln(x) (1-r)\ln(1-u(k^\star))}\\
    \end{align*}

Using this inequality in $\frac{dk^\star(r)}{dr}$ we have
\begin{align*}
    \frac{dk^\star(r)}{dr} &> -\frac{u(k^\star)^2(1-u(k^{\star}))}{2(c+k^\star)\ln(x)u'(k^\star)r (1-r)}\\
    &=-\frac{u(k^\star)^2(1-u(k^{\star}))}{2(c+k^\star)\ln(x)u'(k^\star)r (1-r)}\\
    &= -\frac{u(k^\star)^2}{2\ln(x)r (1-r)} \cdot \frac{(1-u(k^\star))}{(c+k^\star)u'(k^\star)}\\
    &= -\frac{u(k^\star)^2}{2\ln(x)r (1-r)} \cdot \frac{1}{-\ln(1-u(k^\star))}\\
    &\geq \frac{u(k_\ell)^2}{2\ln(x)r (1-r)\ln(1-u(+\infty))}\\
    &=\frac{u(k_\ell)^2}{2\ln(x)r (1-r)\ln(1-r)}\\
    &=\frac{r(1-x^{k_\ell})^2}{2\ln(x)(1-r)\ln(1-r)}.
\end{align*}


It then follows that
\begin{align}
    k(r) &= k(\epsilon) + \int_\epsilon^r \frac{dk(y)}{dy} dy\\
    &> k(\epsilon) + \frac{(1-x^k_\ell)^2}{2\ln(x)}\int_\epsilon^r \frac{y}{(1-y)\ln(1-y)}dy
\end{align}
Since, when $y \to 1$, we have $\frac{y}{(1-y)\ln(1-y)} \sim \frac{1}{(1-y)\ln(1-y)}$,
we have that $\int_\epsilon^r \frac{y}{(1-y)\ln(1-y)}dy \sim \int_\epsilon^r \frac{1}{(1-y)\ln(1-y)}dy \sim \ln \ln \frac{1}{1-r}$ thus, 
the RHS is equivalent to $\frac{ (1-x^{k_l})^2}{-2\ln(1-\sigma_{\min}^2)} \cdot \ln\ln\frac{1}{1-r}$ when $r\to1$.
\end{proof}

\begin{proposition}\label{thm:gain-sigma}
    In the limit as $\sigma_{\min}^2 \to 0$ we have that 
    \[
    F(1) \geq (C+1) F(k^\star).
    \]
    The cost savings is at least on the order of $C$.
\end{proposition}

\begin{proof}
    We consider first the ratio $\frac{F(1)}{F(k^\star)}$ where $F$ is given by \eqref{eq:stationarity}.
    Let $k_l$ be the lower bound on $k^\star$ from Prop.~\ref{thm:optk}. 
    Recall that $k_l$ satisfies $c+k_l = \nicefrac{u(k_l)}{u'(k_l)}$ (see \eqref{eq:boundaryineq}), then we have
    \begin{align*}
        \frac{F(1)}{F(k^\star)} &>\frac{F(1)}{F(k_l)} \\
        &=\frac{c+1}{-\ln(1-u(1))} \cdot \frac{-\ln(1-u(k_l))}{c+k_l}\\
        &=\frac{c+1}{-\ln(1-u(1))} \cdot \frac{ -\ln(1-u(k_l))u'(k_l)}{u(k_l)}\\
        &= (c+1)\frac{u'(k_l)}{-\ln(1-r\sigma_{\min}^2)} \cdot \frac{ -\ln(1-u(k_l))}{u(k_l)}
    \end{align*}
\end{proof}
As $\sigma_{\min}^2 \to 0$ we have that $u(k_l) \to 0$. Therefore $\frac{ -\ln(1-u(k_l))}{u(k_l)} \to 1$. It remains to evaluate the limit $\nicefrac{u'(k_l)}{-\ln(1-r(1-\sigma_{\min}^2))}$. 
\begin{align*}
    \frac{u'(k_l)}{-\ln(1-r\sigma_{\min}^2)} = \frac{-r\ln(1-\sigma_{\min}^2) x^{k_l}}{-\ln(1-r x)} \\
    = \frac{-r\ln(1-\sigma_{\min}^2) }{-\ln(1-r \sigma_{\min}^2)}e^{-ak_l}.
\end{align*}
Again we have that as $\sigma_{\min}^2 \to 0 $ we have that $\nicefrac{-r\ln(1-\sigma_{\min}^2) }{-\ln(1-r \sigma_{\min}^2)} =1$. By the definition of $k_l$  we have that 
\begin{align}
    k_l a = -W_{-1}\!\left(-e^{-(-ca+1)}\right)-1-ac,
\end{align}
so taking the limit as $\sigma_{\min}^2 \to 0$ which gives $a\to 0$ we have that $ak_l \to -W_{-1}(-e^{-1})-1 =0$,
therefore $e^{ak_l} \to 1$.

All together we have that $\lim_{\sigma_{\min}^2 \to 0}\frac{F(1)}{F(k^\star)} > c+1$.

\end{document}